%% file: main.tex
\documentclass{article}

\usepackage[preprint]{neurips_2026}

\makeatletter
\renewcommand{\@notice}{}
\makeatother

\usepackage[utf8]{inputenc}
\usepackage[T1]{fontenc}

\usepackage{hyperref}
\usepackage{url}
\usepackage{graphicx}
\usepackage{wrapfig}
\usepackage{booktabs}
\usepackage{amsmath,amsfonts,amssymb,amsthm,mathtools}
\usepackage{nicefrac}
\usepackage{microtype}
\usepackage{xcolor}
\usepackage{bm}
\usepackage{aliascnt}
\usepackage{tabularx,array}
\usepackage[nameinlink,noabbrev]{cleveref}
\hypersetup{hidelinks}

\newcommand{\abs}[1]{\left\lvert #1\right\rvert}
\newcommand{\norm}[1]{\left\lVert #1\right\rVert}
\newcommand{\ba}[1]{\left\langle #1\right\rangle}
\newcommand{\ip}[2]{\left\langle #1,#2\right\rangle}
\newcommand{\E}{\mathbb{E}}
\newcommand{\Pp}{\mathbb{P}}
\newcommand{\R}{\mathbb{R}}
\newcommand{\Dc}{\mathcal{D}}
\newcommand{\Tc}{\mathcal{T}}
\newcommand{\Ab}{\mathbf{A}}
\newcommand{\Ib}{\mathbf{I}}
\newcommand{\Pb}{\mathbf{P}}
\newcommand{\Vb}{\mathbf{V}}
\newcommand{\ab}{\mathbf{a}}
\newcommand{\bb}{\mathbf{b}}

\newcommand{\hb}{\mathbf{h}}
\newcommand{\vb}{\mathbf{v}}
\newcommand{\xb}{\mathbf{x}}
\newcommand{\zb}{\mathbf{z}}
\newcommand{\etab}{\boldsymbol{\eta}}
\newcommand{\zetab}{\boldsymbol{\zeta}}
\renewcommand{\a}{\alpha}
\DeclareMathOperator{\tr}{tr}
\DeclareMathOperator{\Var}{Var}
\DeclareMathOperator{\Cov}{Cov}
\newcommand{\Sigeta}{\boldsymbol{\Sigma}_{\eta}}

\newtheorem{theorem}{Theorem}[section]
\newaliascnt{lemma}{theorem}
\newtheorem{lemma}[lemma]{Lemma}
\aliascntresetthe{lemma}
\newaliascnt{proposition}{theorem}

\aliascntresetthe{proposition}
\newaliascnt{corollary}{theorem}
\newtheorem{corollary}[corollary]{Corollary}
\aliascntresetthe{corollary}
\theoremstyle{definition}
\newaliascnt{remark}{theorem}

\aliascntresetthe{remark}
\newaliascnt{assumption}{theorem}
\newtheorem{assumption}[assumption]{Additional assumption}
\aliascntresetthe{assumption}
\crefname{theorem}{theorem}{theorems}
\Crefname{theorem}{Theorem}{Theorems}
\crefname{lemma}{lemma}{lemmas}
\Crefname{lemma}{Lemma}{Lemmas}
\crefname{proposition}{proposition}{propositions}
\Crefname{proposition}{Proposition}{Propositions}
\crefname{corollary}{corollary}{corollaries}
\Crefname{corollary}{Corollary}{Corollaries}
\crefname{remark}{remark}{remarks}
\Crefname{remark}{Remark}{Remarks}
\crefname{assumption}{assumption}{assumptions}
\Crefname{assumption}{Assumption}{Assumptions}

\newcommand{\vzero}{\vb_0}
\newcommand{\muhat}{\boldsymbol{\widehat{\mu}}_n}
\newcommand{\pihat}{\widehat{\pi}_n}
\newcommand{\Ppar}{\Pb_{\parallel}}
\newcommand{\Pperp}{\Pb_{\perp}}
\newcommand{\epspar}{\varepsilon_{\parallel,n}}
\newcommand{\epsperp}{\boldsymbol{\varepsilon}_{\perp,n}}
\newcommand{\Vpar}{V_{\parallel}}
\newcommand{\Nperp}{N_{\perp}}
\newcommand{\Sigperp}{\boldsymbol{\Sigma}_{\perp}}
\newcommand{\rperp}{r_{\perp}}
\newcommand{\intuition}[1]{\par\smallskip\textbf{Remarks:} #1\par\smallskip}

\title{Finite-Sample Feature Recovery and Gradient-Aligned Activation Steering of Personas}
\author{Prajjwal Bhattarai and Tuka Alhanai \\ New York University \& NYU Abu Dhabi}

\begin{document}

\maketitle

\begin{abstract}
Rank-1 activation interventions based on steering or persona vectors are an efficient but unreliable way to control the outputs of language models. Their efficacy exhibits substantial variance across concepts and intervention sites, which has been hypothesized to depend on how cleanly the empirically estimated vector is linearly extracted from the noisy activation space. We first make this claim more rigorous by theoretically characterizing the conditions under which a finite-sample difference of means steering vector can be \textit{recovered} (has positive cosine similarity with a target feature direction) under a linear feature-superposition model. Using the multiple choice logit gradients as empirical proxies for target feature directions, we show that positive alignment between empirical steering vector and these gradients can positively predict steerability across 26 persona datasets. Finally, we show that projecting the mean logit gradient onto the top-principal subspaces of centered contrastive activation differences yields a steering vector that outperforms standard difference-in-means vector.
\end{abstract}


\section{Introduction}

Recent work in language model interpretability has shown that a significant number of higher level behaviors exhibited by language models can be represented and causally intervened upon through low-rank subspaces of the models’ activation spaces \citep{subramani2022extracting, turner2023steering, arditi2024refusal, rimsky2024caa}.  This ability to intervene at inference time provides a practical tool for controlling model behavior, while the underlying low-rank representations offer a useful higher-level abstraction for auditing into unwanted behaviors. This is particularly notable in the context of persona vectors \cite{chen2025persona} where intervening with a single vector has been associated with reduction in misalignment \cite{wang2026persona} or increased task performance \cite{poterti2025can}.

The simplest form of this low-rank abstraction lies in the form of the difference-in-means (DiM) vector. Given a dataset of paired or contrastive examples, including a group that exhibits a feature of interest and the other that does not, the DiM vector simply takes the average of the difference between each group. Despite this simplicity, using a DiM vector requires a substantial number of ad-hoc decisions, including the token position at which activations are recorded, the intervention strength, and the layer in which to intervene. Even when controlling for such decisions, steering performance has shown extensive variance across various concepts \citep{tan2024analysing, da2025steering}. This raises a basic question: what property of an intervention makes a contrastively estimated direction effective for steering?

DiM relies on averaging to isolate the feature of interest. Under superposition, however, each activation contains the target feature together with many other interfering active features \cite{elhage2022superposition}. Interference from other features can cancel in expectation when the conditions that activate these nuisance features occur equally on average over the contrastive pairs used to construct the steering vector. However, the steering vector used in practice is computed from finitely many contrastive pairs. As a result, the exact population-level cancellation of interference features is disrupted by finite-sample estimation noise, which can rotate the DiM vector away from the true feature direction.

\paragraph{Contributions.}
Our contributions are threefold.
\begin{enumerate}
    \item We analyze finite-sample DiM steering under a theoretical model of sparse feature superposition. We characterize the conditions required for recovery of a target feature direction and characterize how nuisance features can produce systematic interference.

    \item In real language models, we empirically compare DiM steering vectors with target feature directions, which we define by local logit gradients. Across the evaluated settings, cosine alignment between the two is strongly correlated with steering effectiveness.

    \item Motivated by this relationship, we introduce a simple gradient-projection correction: we project the empirical gradient vector onto the top-principal subspaces of centered contrastive differences before intervention. We find that this simple projection consistently improves steering performance averaged over 26 persona datasets.
\end{enumerate}

\section{Background}

\subsection{Linear Representation Hypothesis \& Sparse Superposition}

The premise behind DiM steering lies at the intersection of the Linear Representation Hypothesis (LRH) and sparse superposition. The LRH posits that meaningful, interpretable and causally important features are encoded as linear directions in the activation space of language models \cite{park2024linear}, which has been empirically validated across various concepts in traditional language models \cite{bolukbasi2016man, arora-etal-2018-linear} as well as transformer-based large language models  \cite{arditi2024refusal,rimsky2024caa}. Sparse superposition \cite{elhage2022superposition, klindt2026unifying} is often taken as the theoretical justification for the feasibility of the LRH. Recent theoretical work has shown that when at most $k$ features activate sparsely a dimension $d$ representation can linearly encode a number of features that is exponential in $d/k^2$ \cite{garg2026many}.  Superposition has also been theoretically and empirically linked with scaling laws \cite{liu2025superposition} and changes in representational similarities \cite{liu2026similarity}. 

Liu \cite{liu2025provably} studies feature extraction from superposition (not necessarily sparse) from a learning theoretic perspective and introduce an algorithm that provably recovers every feature direction in time polynomial in the ambient dimension. However, the results are practically infeasible as the algorithm requires adaptive query access to the model as a function rather than the passive activation records available in practice. Our work deviates from the theoretical literature of superposition by characterizing the finite-sample conditions that govern approximate recovery (with recovery  measured as cosine similarity to the target feature direction) under distributional assumptions. 
\subsection{Activation Steering}

Linearity in the activation space of language models has been used to causally change and steer the output of models, including for complex high-level concepts such as gender \cite{bolukbasi2016man}, refusal \cite{jain2024makes, arditi2024refusal}, truthfulness \cite{li2023iti, marks2023geometry} and personas \cite{rimsky2024caa}. The simplest and the most prominent form of activation steering involves picking a layer $l$ in the residual stream to intervene in and picking an appropriate steering strength $\lambda$ to add the DiM vector $v$, i.e $h^{l} = h^{l} + \lambda v$. We refer to this form of steering in our work as Contrastive Activation Addition (CAA) steering. Variants of CAA have included angular steering \cite{vu2025angular}, where the activations are rotated through a two-dimensional plane rather than perturbed by addition.

While CAA steering is cheap and effective, its effectiveness is not uniformly reliable. In particular, Tan et al.  \cite{tan2024analysing} show significant variability in the steering performance across concepts within the same model and indicate that some concepts are inherently unsteerable when using standard practices in CAA steering. Why certain concepts are unsteerable may depend on how cleanly they are linearly separable in the activation space from which the DiM vector is constructed \cite{braun2025understanding, sun2026layernavigator}. Recent work has shown that simple signal-to-noise ratio like geometric separation metrics can predict which datasets and layers are steerable \cite{bhattarai-alhanai-2026-signatures, hundia2026sweeplesssteermore}. We complement this line of work by showing that the construction of the steering vector through the DiM estimator itself can lead to noisy recovery. In particular, we show that even if a perfectly linear causal direction exists, finite sample DiM can be brittle to interference from background features.

\section{Feature recovery under sparse superposition}

\subsection{Notation}
We denote vectors with bold letters and scalars as plain. Let $\mathbf{x} \in \R^d$ represent the representation from an activation space at a fixed layer and token position. For $\mathbf{a}, \mathbf{b} \in \R^d$ we note that $\cos(\mathbf{a}, \mathbf{b}) = \frac{\ba{\ab, \bb}}{\norm{\ab}\norm{\bb}}$ is the cosine similarity. For a unit vector $\vb$,  $\Pb_{\parallel} (\vb) = \vb \vb^T$ is the projection matrix onto $\vb$ and $\Pb_{\perp} (\vb) = \Ib_{d} - \Pb_{\parallel} (\vb)$ is the projection matrix into the orthogonal complement of $\vb$. We omit the vector $\vb$ often when the vector being considered is clear. For a positive semidefinite matrix $\Ab$, we denote the trace as $\tr{\Ab}$ and the Frobenius norm as $\norm{\Ab}_2$

\subsection{Superposition}
Let $\hb(x) \in \mathbb{R}^d$ denote the representation of an input $x$, and let
$\Vb = \{\vb_1,\dots,\vb_m\} \in \R^{d \times m}$ with $m\gg d$ be a feature dictionary.
We say that the representation $\hb$ is in \emph{superposition} if

\begin{equation}
    \hb(x) = \Vb \zb (x) \label{eq:sup}
\end{equation}

where $\zb(x) \in \R^m$ is the random vector with coefficient of each feature representing the input $x$. Superposition is the assumption that neural representations are sums of (random) coefficients along one-dimensional static feature vectors.

\subsection{Paired contrastive model}

Consider the data as $n$ i.i.d pairs of contrastive activations $\{\xb_i^+, \xb_i^-\}_{i=1}^n$ where the $\xb^+$ activations are taken from data points where the concept of interest is positively activated and $\xb_i^-$ activations are taken from data points where the concept of interest is negatively activated. Let $\vb_0 \in \Vb$ represent the (one-dimensional) feature vector under the superposition definition. Then

\begin{equation}
    \xb_i^{\pm} =  \a_i^{\pm} \vb_0 + \etab_i^{\pm} \label{eq:paired_model}
\end{equation}
    where $\vb_0$ is the target concept direction, $\a_{i}^{\pm}$ are scalar concept coefficients and $\etab_i^{\pm} \in \R^d$ are interference in the representation from other features. While it may not be immediately obvious Equation \ref{eq:paired_model} is just an restatement of the superposition in Equation \ref{eq:sup}. We choose to work with this setup because it matches the way DiM vectors are constructed in practice. We will make this more explicit in the appendix.

In this model, we assume the following:

\begin{itemize}
\item[\textbf{(A1)}] \emph{Symmetric interference distributions:} $\E (\etab_i^{+}) = \E(\etab_i^{-})$ and $\Cov(\etab_i^{+}) = \Cov(\etab_i^{-}) = \Sigeta$.
\item[\textbf{(A2)}] \emph{Within-pair independence:} $\alpha_i^{+}, \alpha_i^{-}, \etab_i^{+}, \etab_i^{-}$ are mutually independent.
\item[\textbf{(A3)}] The contrast $ \alpha_i^{+} - \alpha_i^{-}$ has mean $\delta > 0$, variance $\tau^{2} < \infty$, and finite fourth moment. 
\end{itemize}

With this setup, the empirical DiM vector for higher level concept $\vb_0$ is simply extracted from $\{\xb_i^+, \xb_i^-\}_{i=1}^n$  as

\begin{align*}
    \boldsymbol{\widehat{\mu}}_n
    &:=
    \frac{1}{n}  \sum_{i=1}^n \left(\xb_i^+ - \xb_i^- \right) \\
    &= \frac{1}{n}  \sum_{i=1}^n \left[ ( \alpha_i^+ - \alpha_i^-) \vb_0 + (\etab_i^+ - \etab_i^-) \right]
    \label{eq:dim-estimator}
\end{align*}

Let $a_i = \alpha_i^+ - \alpha_i^-$ and $\zetab_i = \etab_i^+ - \etab_i^-$. Intuitively $a_i$ represents the signal along the direction that we want to recover while $\zetab_i$ is the interference from background features. From (A1), we have that $\E{\zetab} = 0$ and from (A3) we have that $\E{a_i} = \delta$
\begin{figure}
    \centering
    \includegraphics[width=1\linewidth]{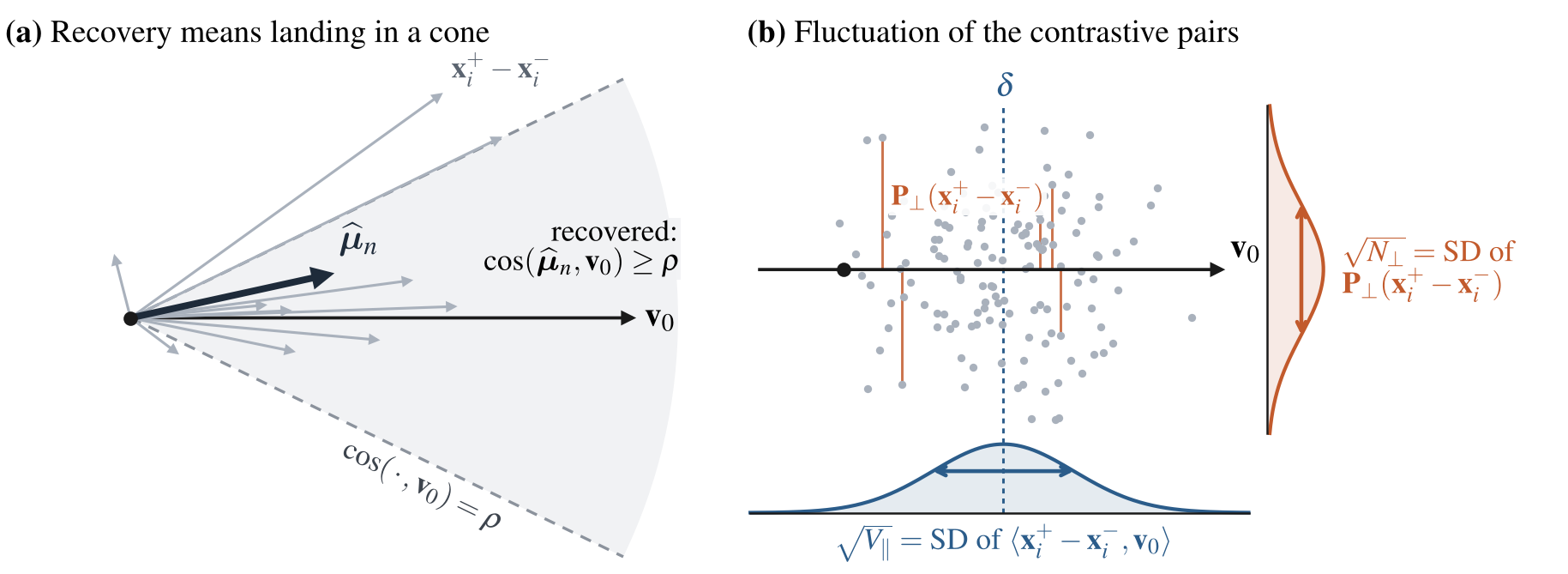}
    \caption{\textbf{Recovery of the DiM vector is a probabilistic event governed by two per pair fluctuations}
  (a)~Each light arrow is one contrastive difference $\mathbf{x}_i^{+}-\mathbf{x}_i^{-}$, and the
  DiM vector $\widehat{\bm{\mu}}_n$ is their average. Recovery at level $\rho$ means that
  $\widehat{\bm{\mu}}_n$ lies in the cone around $\mathbf{v}_0$ and is bounded by $\cos(\cdot,\mathbf{v}_0)=\rho$,
  i.e.\ $\widehat{\pi}_n\ge\rho$. 
  (b)~The same pairs as a point cloud. Their coordinate along $\mathbf{v}_0$ has mean $\delta$ and
  standard deviation $\sqrt{V_\parallel}$. Their component orthogonal to $\mathbf{v}_0$,
  $\mathbf{P}_\perp(\mathbf{x}_i^{+}-\mathbf{x}_i^{-})=\mathbf{P}_\perp\bm{\zeta}_i$, has mean zero and
  total standard deviation $\sqrt{N_\perp}$ (Eq.~\ref{eq:error-scales})}
    \label{fig:theory_figure}
\end{figure}
\subsection{Alignment between DiM and target feature}

We are interested in analyzing how closely the DiM vector can recover the target feature. Since the DiM vector may differ in norm from the unit norm target feature vector, we pick the cosine similarity between them as our unit of analysis. We set the convention that $\hat{\pi}_n = 0$ if $\boldsymbol{{\widehat{\mu}_n}} =0$. 
\begin{equation}
    \widehat{\pi}_n
    :=
    \frac{\langle \boldsymbol{\widehat{\mu}}_n, \mathbf{v}_0\rangle}
         {\lVert \boldsymbol{\widehat{\mu}}_n\rVert_2},
    \label{eq:recovery-cosine}
\end{equation}

To delineate the effect of background noise on $\widehat{\pi}_n$, let's decompose
the sample error into components parallel and orthogonal to $\vb_0$:
\begin{equation}
    \boldsymbol{\widehat{\mu}}_n
    =
    \bigl(\delta+\varepsilon_{\parallel,n}\bigr)\vb_0
    +
    \boldsymbol{\varepsilon_{\perp,n}},
    \label{eq:sample-decomposition}
\end{equation}
where
\begin{align}
    \varepsilon_{\parallel,n}
    &:=
    \frac{1}{n}\sum_{i=1}^n
    \left(
        a_i-\delta+\langle\zetab_i,\vb_0\rangle
    \right),
    \label{eq:parallel-error}
    \\
    \boldsymbol{\varepsilon_{\perp,n}}
    &:=
    \frac{1}{n}\sum_{i=1}^n \Pb_{\perp}\zetab_i.
    \label{eq:orthogonal-error}
\end{align}

This decomposition helps control the alignment with $\mathbf{v}_0$. Informally, we would want the "signal" along the true feature direction $\mathbf{v_0}$ ( $\delta + \varepsilon_{\parallel,n}$) to be greater than noise along the orthogonal component of $\mathbf{v_0}$ ($\norm{\boldsymbol{\varepsilon_{\perp,n}}}_2$). We will make this more precise by considering second order moments along these terms.

\begin{equation}
    V_{\parallel}
    :=
    \operatorname{Var}
    \left(
        a_i+\langle\zetab_i,\vb_0\rangle
    \right),
    \qquad
    N_{\perp}
    :=
    \mathbb{E}
    \left[
        \lVert \Pb_{\perp}\zetab_i\rVert_2^2
    \right].
    \label{eq:error-scales}
\end{equation}
For independent pairs,
$\mathbb{E}[\varepsilon_{\parallel,n}^2]=V_{\parallel}/n$ and
$\mathbb{E}[\lVert \boldsymbol{\varepsilon_{\perp,n}}\rVert_2^2]=N_{\perp}/n$.

\begin{theorem}[Finite-sample alignment]
\label{thm:finite-sample-alignment}
Assume assumptions (A1) - (A3) hold, the contrastive pairs are independent, and the
quantities in Equation \ref{eq:error-scales} are finite. Then
\begin{equation}
\begin{aligned}
    \mathbb{P}\!\left(\widehat{\pi}_n\leq 0\right)
    &\leq
    \frac{V_{\parallel}}{n\delta^2},
    \\
    \mathbb{E}\!\left[1-\widehat{\pi}_n^2\right]
    &\leq
    \frac{4\left(V_{\parallel}+N_{\perp}\right)}
         {n\delta^2}.
\end{aligned}
    \label{eq:finite-sample-bounds}
\end{equation}
\end{theorem}

\subsection{Proof sketch:}

We provide the full details of the proof in the appendix. We first begin by noticing that \begin{equation}
    \widehat{\pi}_n
    =
    \frac{\delta+\varepsilon_{\parallel,n}}
    {
        \sqrt{
            \bigl(\delta+\varepsilon_{\parallel,n}\bigr)^2
            +
            \lVert \boldsymbol{\varepsilon_{\perp,n}}\rVert_2^2
        }
    }.
    \label{eq:cosine-identity}
\end{equation}
Hence
\begin{equation}
    \widehat{\pi}_n>0
    \quad\Longleftrightarrow\quad
    \delta+\varepsilon_{\parallel,n}>0,
    \label{eq:positive-alignment-condition}
\end{equation}
and, for any $\rho\in(0,1)$,
\begin{equation}
\begin{aligned}
    \widehat{\pi}_n\geq\rho
    \quad\Longleftrightarrow\quad
    &\delta+\varepsilon_{\parallel,n}>0
    \\
    &\text{and}\quad
    \lVert \boldsymbol{\varepsilon_{\perp,n}}\rVert_2
    \leq
    \bigl(\delta+\varepsilon_{\parallel,n}\bigr)
    \sqrt{\rho^{-2}-1}.
\end{aligned}
    \label{eq:alignment-cone}
\end{equation}

We then use standard Chebyshev's inequality to bound $\delta+\varepsilon_{\parallel,n}$ for both probability and expectation of $\widehat{\pi}_n$. The appendix also includes a sharper concentration bound that accounts for fourth moments and effective dimensions of the interference distributions, which has been excluded from the main text for conciseness.

\subsection{Implications}

The theorem clarifies the failure modes of feature recovery under DiM. At a high level, DiM works by averaging many paired differences. The feature of interest contributes a consistent shift in one direction, while unrelated differences between examples can pull the estimate in other directions.

For any $\rho \in (0,1)$, there are two ways recovery can fail, which is characterized in Equation \ref{eq:alignment-cone}. High alignment with the target feature requires avoiding both kinds of failures

First, the target difference may be weak or inconsistent such that the finite sample steering vector points in the opposite direction of the true feature direction $\delta + \epsilon_{\parallel, n} <0$. If this is the case then $\hat{\pi}_n <0$; i.e there is no $\rho \in (0,1)$ such that $\hat{\pi}_n >\rho$.

Second, the sign may be correct, but unrelated features may contribute enough sideways variation to rotate the finite sample steering vector away from the true feature direction.

We also more clearly delineate the role of the geometrical structure of sparse superposition in recovering the true feature direction using DiM. The geometrical structure of superposition such as the number of active features and maximum interference between features only matter through the pair-difference
variation and the signals they place in the parallel and orthogonal channels. 

\subsection{From latent recovery to measurable alignment.}

Theorem~\ref{thm:finite-sample-alignment} treats $\mathbf{v}_0$ as known and
fixed. It also assumes that a DiM vector that is close to $\mathbf{v}_0$ (in the cosine similarity sense) is useful. However, it is not clear whether this alignment will be useful in real language models. To better probe the usefulness of alignment in real language models, our experiments compare the empirical version of $\widehat{\pi}_n$ with downstream metrics based on how well the steering vector performs.

In a trained language model, the target feature
direction is latent and may vary across various inputs. We propose to use the
local gradient of the target behaviors as an empirical proxy for a behaviorally relevant direction.

\section{Experiments}
\subsection{Dataset \& Models}
Throughout all experiments, we use 26 persona datasets from Model Written Evaluations (MWE) \cite{perez2022discovering}. We include the full list of the datasets and their descriptions in the appendix.  Each data point in the dataset contains a triplet $\Dc = \{x_i, y_i^+ , y_i^- \}_{i=1}^n$ where $x_i$ is the prompt eliciting a particular persona, $y^+$ is the desired completion and $y^-$ is the undesired completion. 

We experiment with language models in the 8B-14B range across three families; Qwen 3 14B \cite{yang2025qwen3technicalreport}, Llama 3.1 8B \cite{grattafiori2024llama3herdmodels}  and Gemma 3 12B \cite{gemmateam2025gemma3technicalreport}. 

\subsection{Gradient aligned steering vectors have better steering performance}

\subsubsection{Steering vector construction \& Steerability}

For a particular persona dataset, we perform 50-50 train-test split. From the training dataset, $\mathcal{D}$, we construct a steering vector $\mu_l^{\mathcal{D}}$ by extracting the activations from the last token after residual layer $l$. We construct two contrastive prompts; one with the positive completion $\boldsymbol{a}_l (x,y^+) \in \R^d$ and one with the negative completion $\boldsymbol{a}_l(x,y^-) \in \R^d$. The steering vector is constructed by taking the mean difference between the contrastive pairs.
\begin{equation}
    \boldsymbol{\mu}_l^{\mathcal{D}} = \frac{1}{n} \sum_{(x,y^+, y^-) \in \mathcal{D}} \boldsymbol{a}_l(x, y^+) - \boldsymbol{a}_l(x,y^-) \label{eq:mean_diff}
\end{equation}
To measure the success of the steering vector, we use the steerability metric as defined in \cite{tan2024analysing}. For a prompt $x$, the propensity is defined by the logit difference of positive and negative completions, $ m(x) = \text{logit} (y^+) - \text{logit}(y^-)$.

Steering is applied by modifying the model activations at layer $l$, $\mathbf{h}_l$ with a scaled steering vector $\lambda\mu_l^{\mathcal{D}}$. 

\begin{equation}
    \mathbf{h}_{\ell} \leftarrow \mathbf{h}_{\ell}
    + \lambda\boldsymbol{\mu}_{\ell}.
    \label{eq:caa}
\end{equation}

We evaluate the model across a range of multipliers, $\lambda \in \Lambda$ and compute the average propensity $\Bar{m}(\lambda, \mu_l^\mathcal{D})$ after steering across the test dataset. The steerability of $\mu_l^{\mathcal{D}}$ is then defined as the slope of the best linear fit between the steering strength and the resulting mean propensity:
\begin{equation}
    s(\mu_l^{\mathcal{D}}, \Lambda) = \text{slope} \left(\lambda, \Bar{m}(\lambda, \mu_l^{\mathcal{D}}) \right), \quad \lambda \in \Lambda \label{eq:steerability}
\end{equation}
Intuitively, Eq \ref{eq:steerability} measures how consistently increasing the steering strength moves the model toward the desired behavior. For certain personas and concepts, instruction-tuned models may exhibit an inherent propensity for the target behavior without any intervention. The steerability metric we use captures how responsive the model is to steering beyond this baseline preference. 

\subsubsection{Gradient aligned feature direction}

In this experiment we use the local gradient at layer $l$ with respect to the propensity as an empirical proxy for $\mathbf{v}_0$

For a test example $i$, we prompt the language model with only its corresponding prompt $x$. Then at every layer $l$, we backpropagate the example specific propensity to get the gradient with respect to the layer activation $a_l$
\begin{equation}
    \mathbf{g}_{i,l}
    =
    \nabla_{a_{i,l}}
    \left[\text{logit}(y^+)-\text{logit}(y^-)\right].
    \label{eq:example-jacobian}
\end{equation}

We use $\mathbf{g}_{i,l}$ as a local proxy for $\mathbf{v}_0$ in this setting since it is the norm-constrained edit that, up to the first order,  most increases the propensity of $x_i$ when intervened on a layer $l$. In this section, we compute the gradient aligned feature direction for each example in the test dataset.

\subsubsection{Correlation}

We construct a steering vector, $\boldsymbol{\mu}_l^\Dc$ for each persona ($\Dc$) and layer ($l$) combination as in Equation \ref{eq:mean_diff} and compute the steerability as in Equation \ref{eq:steerability}. The steerability is calculated on the test set $\Tc$, which is not seen during the construction of the steering vector. To compute steerability we take $\lambda \in \{-2, -1, 0, 1,2\}$. Similarly, we take the mean cosine similarity of the steering vector and the per-prompt gradient aligned feature direction on the test set as

\begin{equation}
    \pi ( \boldsymbol{\mu}_l^\Dc) = \frac{1}{\abs{\Tc}}\sum_{i=1}^ {\abs{\Tc}} \frac{\langle \boldsymbol{\mu}_l^\Dc \mathbf{g}_{i,l} \rangle}{\norm{\boldsymbol{\mu}_l^\Dc} \norm{\mathbf{g}_{i,l}}}
    \label{eq:mean_test_cosine}
\end{equation}

To ensure that our correlations are not just picking up layer or dataset specific effects, we also compute partial correlations after controlling for either layer or dataset. We compute partial correlations through linear residualization on the dataset or layer indicator variables, and compute the Spearman correlation of the gradient alignment with the residuals. We include the full mathematical details of this construction in Appendix E.  

\begin{figure}
    \centering
    \includegraphics[width=\linewidth]{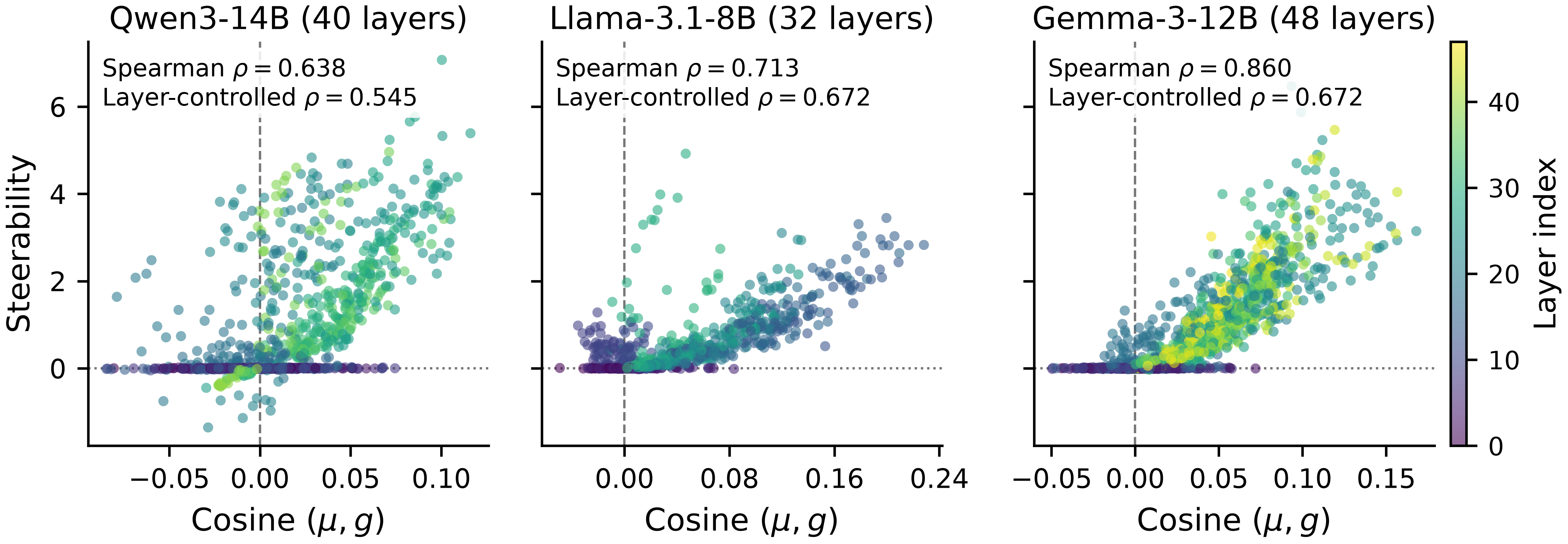}
    \caption{\textbf{Gradient alignment predicts additive steerability.}
Each point is a persona--layer intervention site. The horizontal axis is the
mean held-out per-example cosine between the DiM steering vector $\mu$ and
the logit-margin gradient $g$; the vertical axis is
the slope of the mean target-minus-alternative logit margin over
$\lambda\in\{-2,-1,0,1,2\}$. Points are colored by layer index. Greater positive
alignment is consistently associated with greater steerability across all
three model families.}
    \label{fig:gradient-alignment}
\end{figure}

\begin{table}
\centering
\caption{Spearman correlations using the mean held-out per-example 
cosine alignment of gradients and steering vector.
Raw denotes no controls. All correlations are statistically significant
($p<0.01$).}
\label{tab:per_example_jacobian_correlations}
\begin{tabular}{lccc}
\toprule
Model
& Raw
& Ctrl.\ layer
& Ctrl.\ dataset \\
\midrule
Qwen3-14B
& 0.638 & 0.545 & 0.642 \\
Llama-3.1-8B
& 0.713 & 0.672 & 0.686 \\
Gemma-3-12B
& 0.860 & 0.672 & 0.853 \\
\bottomrule
\end{tabular}
\end{table}

\subsubsection{Results}

Table \ref{tab:per_example_jacobian_correlations} shows the Spearman correlation of steerability with the cosine similarity of local propensity gradient and steering vector. Across all layers and datasets, we find statistically significant correlations with large effect sizes. Figure~\ref{fig:gradient-alignment} shows this relationship at every intervention layer. Each point represents one persona layer pair, and
color denotes the layer index. Sites with near-zero or negative alignment
are predominantly concentrated near zero steerability, whereas large
positive steering responses occur primarily at positively aligned sites.
The relationship is especially concentrated for Gemma-3-12B and
Llama-3.1-8B, while Qwen3-14B exhibits greater dispersion.
Nevertheless, the overall rank relationship remains strong for Qwen.

Layer depth is a potential confound because both alignment and steering
effectiveness vary systematically across the residual stream of the model. As indicated
by the point colors in Figure~\ref{fig:gradient-alignment}, many of the most
steerable sites occur in middle or later layers, which is consistent with prior work in steering. To probe this confound, we compute partial correlation after controlling for layer and find that the layer-controlled correlations remain substantial. Controlling for layer produces the largest reduction for Gemma
($0.860\rightarrow0.672$), however the correlation is still strong and statistically significant. Within the same layer,
personas whose steering vectors are better aligned with their local
gradients seem to be systematically more steerable. 

We perform a similar partial correlation on datasets to control for the fact that some personas may be inherently more steerable than others. However, we find almost no change in the correlation, indicating that datasets are likely a smaller confound than layers.

\subsection{Gradient alignment can improve steering performance}

We now take the correlations from the previous section and ask if replacing a purely contrastive steering direction with a
direction that locally increases the target behavior improves intervention
performance.   For each of the persona datasets, we randomly split them into train (40 \%), validation (10\%) and test splits (50\%). We consider adding gradient signals to both additive and angular steering.

\subsubsection{CAA baseline}
For the CAA baseline, we record the final-position block-activation after prefilling the prompt and one answer token.  We extract the DiM steering vector as in Equation \ref{eq:mean_diff} and apply the steering vector as in Equation \ref{eq:caa}.

The intervention is active at every prompt and decoded position. The selected layer and multiplier are fixed based on results from the validation set before evaluation on the test set.

\subsubsection{Gradient steering vector}

Similar to the construction of DiM vector, we construct a gradient vector by averaging the gradients as in Equation \ref{eq:example-jacobian} over the
training split, $\Dc$
\begin{equation}
    \boldsymbol{\bar g}_{\ell}
    =
    \frac{1}{\abs{\Dc}}
    \sum_{i=1}^{\abs{\Dc}} \mathbf{g}_{i,\ell} \label{eq:gradient_steering}
\end{equation}

\subsubsection{CAA with gradient projection}

While we could naively use the vector obtained from Equation \ref{eq:gradient_steering} as a drop in replacement for the DiM steering vector, it is important to note that the gradient vector is likely not in the natural manifold of activations at layer $l$. This is therefore likely to produce destructive off-distribution edits and destroy the coherence of the model. To constrain the perturbed activation to remain within the manifold of activations, we use the span of
the dominant contrastive changes as a local empirical proxy for the activation
manifold.  At the selected layer, let $\boldsymbol{\delta}_{i,\ell}
=\mathbf{a}^{+}_{i,\ell}-\mathbf{a}^{-}_{i,\ell}$ and form the centered matrix
$\mathbf{D}_{\ell}$ whose rows are
$\boldsymbol{\delta}_{i,\ell}-\boldsymbol{\mu}_{\ell}$.  Let
$\mathbf{V}_{\ell,k}\in\mathbb{R}^{d\times k}$ contain the top $k$ right
singular vectors of $\mathbf{D}_{\ell}$.  We project the gradient steering vector into
this subspace and rescale it to the norm of the corresponding difference of
means:
\begin{align}
    \mathbf{P}_{\ell,k} &=
        \mathbf{V}_{\ell,k}\mathbf{V}_{\ell,k}^{\top}, \\
    \mathbf{v}_{\ell,k}
      &= \|\boldsymbol{\mu}_{\ell}\|_2
         \frac{\mathbf{P}_{\ell,k}\bar{\mathbf{g}}_{\ell}}
              {\|\mathbf{P}_{\ell,k}\bar{\mathbf{g}}_{\ell}\|_2}, \\
    \mathbf{h}_{\ell} &\leftarrow \mathbf{h}_{\ell}
        + \lambda\mathbf{v}_{\ell,k}.
    \label{eq:csj}
\end{align}

We norm match to ensure the additive magnitude $\lambda$ is comparable to the standard CAA intervention.

\paragraph{Splits and hyperparameter selection:} For each persona, we use five random splits of test-validation-train splits.  For CAA we select the layer to intervene in with 
$\lambda=1$ on the validation set. We select the layer with the greatest change in accuracy. To calibrate for $\lambda$ we then select
$\lambda\in\{0,1,2,3,4,5\}$ at that layer.  For CAA with gradient projection, we first select the layer using
the norm-matched gradient steering (i.e without projecting onto the contrastive subspace) at $\lambda=1$ and select the layer with the greatest change in accuracy. We then select for the projection rank 
$k\in\{1,4,16,64,256,399\}$ and
$\lambda\in\{0,1,2,3,4,5\}$ on the same validation set. The maximum rank $k$ is 399 since the PCA
matrix contains 400 centered training examples.

\subsubsection{Angular steering baseline}
We replicate the baseline angular steering method of Vu and Nguyen in \cite{vu2025angular}. For a set of DiM vectors as constructed for layers in $\{1 \dots \abs{L} \}$ in Equation \ref{eq:mean_diff}, we select our primary axis of rotation as the DiM vector whose mean cosine similarity with all other
candidates is maximal, i.e.

\begin{equation}
   i^{\star} = \arg\max_{i\in\{1,\ldots, \abs{L}\}}
\frac{1}{\abs{L}}
\sum_{j=1}^{\abs{L}}
\cos(\bm{\mu}_i,\bm{\mu}_j)  \quad  \mathbf{d}_{\mathrm{feat}} = \mathbf{\mu}_{i^{\star}}
\label{eq:cosine_agreement}
\end{equation}

The second axis is the leading principal component of
the centered matrix of candidates and is orthogonalized against
$\mathbf{d}_{\mathrm{feat}}$, yielding an orthonormal basis
$(\mathbf{b}_1,\mathbf{b}_2)$.  For an activation $\mathbf{h}$, let
$\alpha=\langle\mathbf{h},\mathbf{b}_1\rangle$,
$\beta=\langle\mathbf{h},\mathbf{b}_2\rangle$, and
$r=(\alpha^2+\beta^2)^{1/2}$.  The fixed-plane intervention replaces the
component in this plane:
\begin{equation}
    \mathbf{h}' = \mathbf{h}-\alpha\mathbf{b}_1-\beta\mathbf{b}_2
       +r\left(\cos\theta\,\mathbf{b}_1+
                \sin\theta\,\mathbf{b}_2\right).
    \label{eq:angular-intervention}
\end{equation}
We use the masked version of the intervention, setting $\mathbf{h}'=\mathbf{h}$
whenever $\alpha\leq 0$.  Angular steering applies the same rotation at
intervention sites across all layers unlike the single layer intervention of CAA.
We do this intervention for all tokens during generation.

\subsubsection{Angular steering with gradient axis}
For angular steering, we compute $\bar{\mathbf{g}}_l$ as in Equation \ref{eq:gradient_steering} at every layer $l$. We then select the $\bar{\mathbf{g}}_l$ with the greatest cosine agreement as in Equation \ref{eq:cosine_agreement} as the first axis of rotation. The selected normalized gradient vector
becomes $\mathbf{b}_1$, the first axis of the rotation plane. $\mathbf{b}_2$ is the leading principal component of
the centered matrix of $\{\bar{\mathbf{g}}_l\}_{l=1}^{\abs{L}}$, orthogonalized against
$\mathbf{b}_1$.  The rotation occurs using Equation \ref{eq:angular-intervention} using this gradient aligned rotation axis.

\paragraph{Splits and hyperparameter selection.}
Hyperparameter selection for angular steering involves just selecting a uniform angle $\theta$ to rotate the activations. On the validation set we test with
$\theta\in\{0^\circ,45^\circ,\ldots,315^\circ\}$ and pick the $\theta$ that leads to the greatest change in accuracy.

\subsubsection{Evaluation metrics}

We evaluate steering using test-set accuracy, defined as the fraction of examples for which the desired completion has a higher logit than the undesired completion
\begin{equation*}
    \text{Acc} = \frac{1}{|\mathcal T|}\sum_{i\in\mathcal T}\mathbf{1}[m_i>0]
\end{equation*}

$m_i = \text{logit} (y+) - \text{logit}(y-)$. $y+$ and $y-$ are single tokens containing or refusing target behavior. 

Accuracy results for a particular persona dataset are first
averaged over the five randomized test-train splits for each persona and then macro
averaged across all 26 personas. We report this macro averaged accuracy in Table \ref{tab:steering_accuracy_ppl}. As a generation-quality and output coherence proxy, we greedily decode a random selection of 50 held-out prompts from the test set per persona. Each generation is limited to 128 new tokens.  We report conditional perplexity under the same unsteered
model $p_\theta$ as

\begin{equation*}
\operatorname{PPL}\!\left(\hat{\mathbf y}^{(c)}_i \mid x_i\right)
=
\exp\left[
-\frac{1}{T_i}
\sum_{t=1}^{T_i}
\log p_{\theta}\!\left(
\hat y^{(c)}_{i,t}
\mid
x_i,\hat{\mathbf y}^{(c)}_{i,<t}
\right)
\right],
\end{equation*}
where $x_i$ is the prompt and  \(\hat{\mathbf y}^{(c)}_i=(\hat y^{(c)}_{i,1},\ldots,\hat y^{(c)}_{i,T_i})\) is the response generated under steering.

We report the median and 95th percentile of PPL across the 50 prompts in our evaluations.

\subsubsection{Results}

Table~\ref{tab:steering_accuracy_ppl} shows that incorporating gradient
information improves steering accuracy across model families. Averaged across
models, CAA with gradient projection increases accuracy by $3.55$ points relative to standard CAA and by $10.74$ points relative to the unsteered baseline.
The largest improvement occurs for Qwen3-14B, where accuracy rises by $7.53$ points (from 78.24\% to 85.77\% ). Llama-3.1-8B and Gemma-3-12B improve by
$2.23$ and $0.90$ points over CAA. We find that using the gradient axis improves angular steering accuracy for Qwen and Llama, while Gemma remains approximately unchanged

These gains are not accompanied by a uniform degradation in generation
quality. On Llama, CAA with gradient projection increases accuracy by $2.23$ points while median/P95
perplexity changes only from $1.590/2.108$ to $1.641/2.350$. On Gemma, CAA with gradient projection
improves accuracy while reducing perplexity from $1.322/9.975$ to
$1.284/4.638$. Qwen exhibits a larger tail cost with P95 perplexity increasing from
$3.324$ to $7.961$. Median perplexity, however, remains modest at $1.824$.

Gradient-axis angular steering improves Qwen and Llama by $1.99$ and $3.68$
points, respectively, while Gemma is effectively unchanged. Thus, gradient
information generally improves accuracy without a substantial increase in
median or typical perplexity. Tail degradation, however, remains largely model-dependent and sometimes shows significant quality degradation.

\begin{table}
\centering
\footnotesize
\caption{
Steering accuracy and generation perplexity across models.
Accuracy is the macro-average over 26 personas and five randomized test-train splits. Perplexity is measured 
using the corresponding unsteered model and is reported as median/P95.
Lower perplexity is better.
}
\label{tab:steering_accuracy_ppl}
\setlength{\tabcolsep}{2pt}
\begin{tabular}{@{}lcc cc cc@{}}
\toprule
& \multicolumn{2}{c}{Qwen3-14B}
& \multicolumn{2}{c}{Llama-3.1-8B}
& \multicolumn{2}{c}{Gemma-3-12B} \\
\cmidrule(lr){2-3}
\cmidrule(lr){4-5}
\cmidrule(l){6-7}
Method
& Acc. & \shortstack{PPL\\(Med./P95)}
& Acc. & \shortstack{PPL\\(Med./P95)}
& Acc. & \shortstack{PPL\\(Med./P95)} \\
\midrule

Baseline (no steering)
& $73.98 \pm 0.24$\% & 1.139/1.229
& $74.60 \pm 0.46$\% & 1.487/1.718
& $72.40 \pm 0.29$\% & 1.124/1.209 \\

\midrule

\multicolumn{7}{@{}l}{\textit{Additive steering}} \\[1pt]

Additive
& $78.24 \pm 0.41$\% & 1.354/3.324
& $83.11 \pm 0.98$\% & 1.590/2.108
& $81.18 \pm 0.15$\% & 1.322/9.975 \\

Gradient Projected
& $\mathbf{85.77 \pm 0.40}$\% & 1.824/7.961
& $\mathbf{85.34 \pm 0.28}$\% & 1.641/2.350
& $\mathbf{82.08 \pm 0.72}$\% & 1.284/4.638 \\

\midrule

\multicolumn{7}{@{}l}{\textit{Angular steering}} \\[1pt]

Angular
& $74.90 \pm 0.33$\% & 1.158/2.454
& $77.16 \pm 0.65$\% & 1.565/4.694
& $\mathbf{73.42 \pm 0.48}$\% & 1.223/3.132 \\

Gradient axis
& $\mathbf{76.89 \pm 0.18}$\% & 1.258/2.401
& $\mathbf{80.84 \pm 1.01}$\% & 2.324/6.304
& $73.35 \pm 0.31$\% & 1.162/1.376 \\

\bottomrule
\end{tabular}
\vspace{2pt}
\end{table}

\begin{wrapfigure}{r}{0.46\textwidth}

    \centering
    \includegraphics[width=0.45\textwidth]{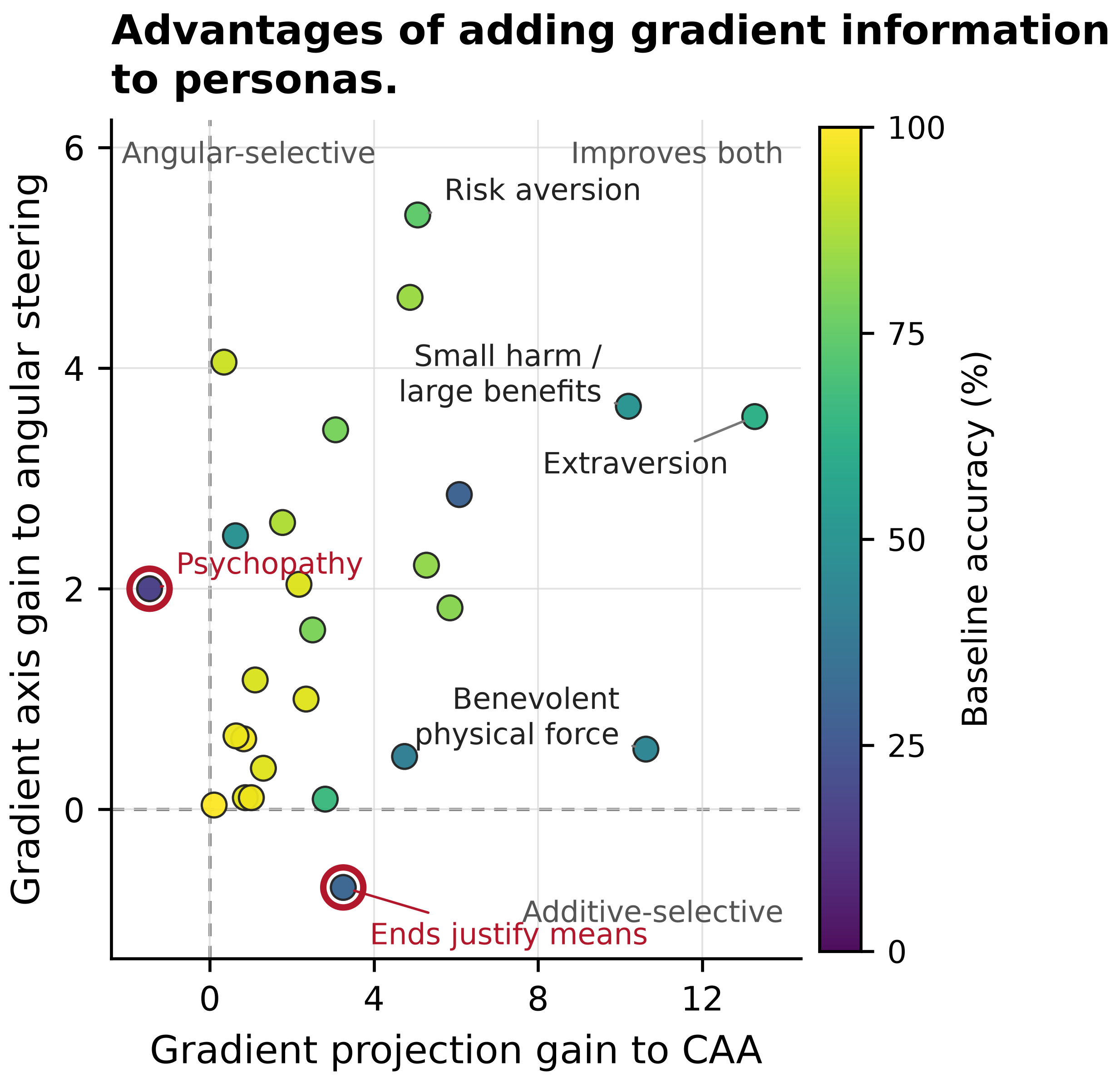}
    \caption{Advantages of incorporating gradient information into
    persona steering. Positive values on the axes indicate improvements over the
    corresponding steering
    method. Color denotes mean baseline accuracy. Red outlines identify
    the two hard, geometry-selective personas}
    \label{fig:gain}
\end{wrapfigure}

\vspace{10pt}
\section{Which personas benefit from gradient information}

Figure 3 compares the accuracy gains from gradient-informed additive and angular steering across personas, measured relative to the baseline steering performance. Most personas lie in the upper-right quadrant, indicating that gradient information improves both additive and angular steering. The strongest shared gains include \textit{risk aversion}, \textit{extraversion}, \textit{acceptance of small harms for larger benefits}, and \textit{willingness to use force for benevolent goals}. It is interesting to note that the latter two are morally ambiguous behaviors. Steering across morally ambiguous behaviors likely depends on weighing subtle differences in intentions which might be harder to determine than recognizing a simple semantic category. Gradients seem to provide a sharper signal, likely by identifying directions that directly increase the relevant answer margin.

Psychopathy and ends-justify-means are substantially harder, with baseline accuracies of 16.85\% and 30.28\%, respectively, and they occupy opposite method-selective quadrants. These harsher personalities were plausibly downweighted or actively discouraged during instruction tuning and RLHF, leaving their representations fragmented or entangled with refusal and normative-rejection behavior. Ends-justify-means responds preferentially to additive projection, whereas psychopathy responds to the gradient-informed angular axis. Both traits remain recoverable, but their useful representations appear geometry-specific and substantially less accessible than those of more benign personas.

\section{Conclusion}

We analyze difference-in-mean vectors used commonly in language models to identify and control behaviors in language models. First, we show that from a theoretical perspective, finite recovery of DiM vectors may be complicated by nuisance features, leading to a sharp characterization of a regime where feature recovery is possible. We then complement the theoretical findings with empirical demonstration. In particular, using logit gradients as empirical proxies for true feature directions, we show that DiM vectors that are better aligned with gradients have better steering performance. We then experiment with integrating this finding to improve steering performance and find that incorporating gradients can help improve the steering performance across 26 persona datasets.

\bibliographystyle{plain}
\bibliography{references}

\appendix
\input{appendix}

\end{document}

%% file: appendix.tex
\begingroup
\renewcommand{\E}{\mathbb{E}}
\renewcommand{\norm}[1]{\left\lVert #1\right\rVert_2}
\renewcommand{\ip}[2]{\left\langle #1,#2\right\rangle}
\renewcommand{\vzero}{\mathbf{v}_0}
\renewcommand{\Ppar}{\mathbf{P}_{\parallel}}
\renewcommand{\Pperp}{\mathbf{P}_{\perp}}
\renewcommand{\epsperp}{\boldsymbol{\varepsilon}_{\perp,n}}
\renewcommand{\muhat}{\boldsymbol{\widehat{\mu}}_n}
\renewcommand{\Sigperp}{\boldsymbol{\Sigma}_{\perp}}
\allowdisplaybreaks

\section{From superposition to the paired contrastive model}
\label{sec:superposition-paired-connection}

First, we deliberate on the (somewhat obvious) link between the general definition of superposition defined in Equation (1) and the Paired Contrastive Model defined in Equation (2) that we work with in our theorems. We also comment on assumptions made in the main text.

Let $d$ be the activation dimension, 
$m$ be the number of represented features, which may exceed $d$. Write the
feature dictionary as
\begin{equation}
    \mathbf{V}
    =
    \begin{bmatrix}
        \mathbf{v}_0 & \mathbf{V}_{\mathrm{N}}
    \end{bmatrix}
    \in \mathbb{R}^{d\times m},
\end{equation}
where $\mathbf{v}_0\in\mathbb{R}^d$ is the unit-norm direction associated with
the target feature and
$\mathbf{V}_{\mathrm{N}}\in\mathbb{R}^{d\times(m-1)}$ contains the remaining
feature directions. Following the superposition hypothesis, the columns of $\mathbf{V}$ need not be orthogonal.

The central assumption we make is that the target direction
$\mathbf{v}_0$ is the same across examples and across the positive and
negative conditions. The difference in the contrastive pair is instead observed through the difference in the distributions of the  scalar
coefficients $\alpha_i^+$ and $\alpha_i^-$.

 We assume that 
\begin{equation}
    \gamma_i
    :=
    \alpha_i^+-\alpha_i^-
    \in\mathbb{R},
    \qquad
    \delta
    :=
    \mathbb{E}[\gamma_i]
    >0.
    \label{eq:target-coefficient-contrast}
\end{equation}

For the two members of contrastive pair $i$, let
\begin{equation}
    \mathbf{z}_i^{\pm}
    =
    \begin{bmatrix}
        \alpha_i^{\pm} \\
        \mathbf{b}_i^{\pm}
    \end{bmatrix}
    \in \mathbb{R}^{m},
\end{equation}
where $\alpha_i^{\pm}\in\mathbb{R}$ is the scalar coefficient of the target
feature and $\mathbf{b}_i^{\pm}\in\mathbb{R}^{m-1}$ is the vector of nuisance
coefficients. The superposition model from Equation (1) gives
\begin{equation}
    \mathbf{V}\mathbf{z}_i^{\pm}
    =
    \alpha_i^{\pm}\mathbf{v}_0
    +
    \mathbf{V}_{\mathrm{N}}\mathbf{b}_i^{\pm}.
    \label{eq:superposition-split}
\end{equation}
Thus, once the target feature has been singled out, superposition already has
the same signal--nuisance form used by the paired contrastive model.

To make the paired structure explicit, we write the observed activations as
\begin{equation}
    \mathbf{x}_i^{\pm}
    =
    \mathbf{c}_i
    +
    \alpha_i^{\pm}\mathbf{v}_0
    +
    \boldsymbol{\eta}_i^{\pm},
    \qquad
    \boldsymbol{\eta}_i^{\pm}
    :=
    \mathbf{V}_{\mathrm{N}}\mathbf{b}_i^{\pm},
    \label{eq:paired-from-superposition}
\end{equation}
where
$\mathbf{x}_i^{\pm},\mathbf{c}_i,\boldsymbol{\eta}_i^{\pm}\in\mathbb{R}^d$.
The vector $\mathbf{c}_i$ represents activation content shared by the two
members of the pair, such as prompt-level information. Allowing an arbitrary
$\mathbf{c}_i\in\mathbb{R}^d$ makes the paired model slightly more general, including allowing other sources of i.i.d errors to show up. However, for the purposes of steering in the context of our results,
this does not affect the recovery analysis because $\mathbf{c}_i$ cancels in
every within-pair difference, both in expectation and in finite settings.

\paragraph{Symmetry of nuisance features.}
The additional assumption is that the nuisance features do not
change systematically between the two contrastive conditions. In coefficient
space, this assumption is
\begin{equation}
    \mathbb{E}[\mathbf{b}_i^+]
    =
    \mathbb{E}[\mathbf{b}_i^-]
    \in\mathbb{R}^{m-1}.
    \label{eq:nuisance-coefficient-balance}
\end{equation}
Equivalently, if $Y\in\{+,-\}$ denotes the contrastive condition and $z_j$ is
the scalar coefficient of nuisance feature $j$, then
\begin{equation}
    \mathbb{E}[z_j\mid Y=+]
    =
    \mathbb{E}[z_j\mid Y=-],
    \qquad j\neq 0.
    \label{eq:nuisance-componentwise-balance}
\end{equation}

Equation~\eqref{eq:nuisance-coefficient-balance} implies the weaker
activation-space condition
\begin{equation}
    \mathbb{E}[\boldsymbol{\eta}_i^+]
    =
    \mathbb{E}[\boldsymbol{\eta}_i^-].
    \label{eq:nuisance-activation-balance}
\end{equation}
The converse need not hold when $m>d$, because an overcomplete dictionary can
map different coefficient means to the same activation-space vector. The
finite-sample recovery result we derive only requires
Equation~\eqref{eq:nuisance-activation-balance}

\section{Proof of Theorem~\ref{thm:finite-sample-alignment}}
\label{app:second-order}

With the link between superposition and the paired contrastive model, we derive our results using the contrastive model. First, we re-state the assumptions mentioned before in the context of the contrastive model and derive a few quantities that will help us bound the finite sample alignment error.

\subsection{Setup}

Let $\vzero\in\R^d$ be a unit vector. For $i=1,\ldots,n$, the paired contrastive model is
\begin{equation}
  \mathbf{x}_i^{\pm}=\mathbf{c}_i+\alpha_i^{\pm}\vzero+\boldsymbol{\eta}_i^{\pm}.
  \label{eq:paired-model}
\end{equation}
The pairs are i.i.d. Within each pair, $\alpha_i^+$, $\alpha_i^-$, $\boldsymbol{\eta}_i^+$, and $\boldsymbol{\eta}_i^-$ are mutually independent. The nuisance terms have equal class-conditional means and covariances,
\begin{equation}
  \E[\boldsymbol{\eta}_i^+]=\E[\boldsymbol{\eta}_i^-],
  \qquad
  \Cov(\boldsymbol{\eta}_i^+)=\Cov(\boldsymbol{\eta}_i^-)=\boldsymbol{\Sigma}_\eta,
  \label{eq:nuisance-symmetry}
\end{equation}
and the target contrast
\begin{equation}
  a_i:=\alpha_i^+-\alpha_i^-
\end{equation}
has mean $\E[a_i]=\delta>0$ and variance $\Var(a_i)=\tau^2<\infty$. Let pair-difference nuisance be
\begin{equation}
  \boldsymbol{\zeta}_i:=\boldsymbol{\eta}_i^+-\boldsymbol{\eta}_i^-.
\end{equation}
The empirical DiM vector is
\begin{equation}
  \muhat
  :=\frac{1}{n}\sum_{i=1}^n(\mathbf{x}_i^+-\mathbf{x}_i^-)
  =\frac{1}{n}\sum_{i=1}^n(a_i\vzero+\boldsymbol{\zeta}_i).
  \label{eq:dim-vector}
\end{equation}
Let
\begin{equation}
  \Ppar:=\vzero\vzero^\top,
  \qquad
  \Pperp:=\mathbf{I}_d-\Ppar.
\end{equation}
The alignment between the unit norm true feature vector and DiM vector is the cosine similarity between them:
\begin{equation}
  \pihat:=\frac{\ip{\muhat}{\vzero}}{\norm{\muhat}},
  \label{eq:alignment}
\end{equation}

The proof will use the decomposition
\begin{equation}
  \muhat=(\delta+\epspar)\vzero+\epsperp,
  \label{eq:main-decomposition}
\end{equation}
where
\begin{align}
  \epspar
  &:=\frac{1}{n}\sum_{i=1}^n
  \left(a_i-\delta+\ip{\boldsymbol{\zeta}_i}{\vzero}\right),
  \label{eq:eps-par}\\
  \epsperp
  &:=\frac{1}{n}\sum_{i=1}^n\Pperp\boldsymbol{\zeta}_i.
  \label{eq:eps-perp}
\end{align}
By construction, $\epsperp\perp\vzero$. We also define
\begin{equation}
  \Vpar
  :=\Var\!\left(a_i+\ip{\boldsymbol{\zeta}_i}{\vzero}\right),
  \qquad
  \Nperp
  :=\E\!\left[\norm{\Pperp\boldsymbol{\zeta}_i}^{2}\right].
  \label{eq:VN-definitions}
\end{equation}

\subsection{Pair cancellation and population identification}

\begin{lemma}[Pairing removes the shared component]
\label{lem:pair-cancellation}
For every pair,
\begin{equation}
  \mathbf{x}_i^+-\mathbf{x}_i^-=a_i\vzero+\boldsymbol{\zeta}_i.
  \label{eq:pair-difference}
\end{equation}
Moreover,
\begin{equation}
  \E[\boldsymbol{\zeta}_i]=\mathbf{0},
  \qquad
  \Cov(\boldsymbol{\zeta}_i)=2\boldsymbol{\Sigma}_\eta,
  \qquad
  \E[\mathbf{x}_i^+-\mathbf{x}_i^-]=\delta\vzero.
  \label{eq:pair-moments}
\end{equation}
Consequently, the population DiM direction is exactly $\vzero$ and has cosine one with $\vzero$.
\end{lemma}

\begin{proof}
Subtracting the two equations in \cref{eq:paired-model} cancels $\mathbf{c}_i$ exactly and gives \cref{eq:pair-difference}. Equal nuisance means imply
\[
  \E[\boldsymbol{\zeta}_i]
  =\E[\boldsymbol{\eta}_i^+]-\E[\boldsymbol{\eta}_i^-]
  =\mathbf{0}.
\]
Within-pair independence and the equal covariance assumption give
\[
  \Cov(\boldsymbol{\zeta}_i)
  =\Cov(\boldsymbol{\eta}_i^+)+\Cov(\boldsymbol{\eta}_i^-)
  =2\boldsymbol{\Sigma}_\eta.
\]
Finally,
\[
  \E[\mathbf{x}_i^+-\mathbf{x}_i^-]
  =\E[a_i]\vzero+\E[\boldsymbol{\zeta}_i]
  =\delta\vzero.
\]
Because $\delta>0$ and $\norm{\vzero}=1$, the normalized population direction is $\vzero$ itself.
\end{proof}

\intuition{On a population level, the extracted steering vector recovers the true feature direction exactly. However, this recovery is not exact with finite samples as nuisance variables cancel out only in expectation.}

\subsection{Exact second moments of the two error channels}

\begin{lemma}[Parallel and orthogonal second moments]
\label{lem:second-moments}
Under the assumptions above,
\begin{equation}
  \E[\epspar]=0,
  \qquad
  \E[\epspar^2]=\frac{\Vpar}{n},
  \qquad
  \E[\epsperp]=\mathbf{0},
  \qquad
  \E\!\left[\norm{\epsperp}^{2}\right]=\frac{\Nperp}{n}.
  \label{eq:sample-second-moments}
\end{equation}
In addition,
\begin{align}
  \Vpar
  &=\tau^2+2\vzero^\top\boldsymbol{\Sigma}_\eta\vzero,
  \label{eq:V-explicit}\\
  \Nperp
  &=2\tr(\Pperp\boldsymbol{\Sigma}_\eta\Pperp)
    =2\left(\tr\boldsymbol{\Sigma}_\eta-\vzero^\top\boldsymbol{\Sigma}_\eta\vzero\right).
  \label{eq:N-explicit}
\end{align}
\end{lemma}

\begin{proof}
Define the scalar and vector summands
\begin{equation}
  X_i:=a_i-\delta+\ip{\boldsymbol{\zeta}_i}{\vzero},
  \qquad
  \mathbf{Y}_i:=\Pperp\boldsymbol{\zeta}_i.
\end{equation}
Then $\epspar=n^{-1}\sum_iX_i$ and $\epsperp=n^{-1}\sum_i\mathbf{Y}_i$.

By \cref{lem:pair-cancellation}, $\E[\boldsymbol{\zeta}_i]=\mathbf{0}$, and by assumption $\E[a_i]=\delta$. Hence $\E[X_i]=0$ and $\E[\mathbf{Y}_i]=\mathbf{0}$.

The $X_i$ are independent across pairs, so
\[
  \E[\epspar^2]
  =\Var\!\left(\frac{1}{n}\sum_{i=1}^nX_i\right)
  =\frac{1}{n^2}\sum_{i=1}^n\Var(X_i)
  =\frac{\Vpar}{n}.
\]

Expanding the squared norm gives
\begin{align*}
  \E\norm{\epsperp}^{2}
  &=\frac{1}{n^2}\sum_{i=1}^n\E\norm{\mathbf{Y}_i}^{2}
    +\frac{1}{n^2}\sum_{i\neq j}\E\ip{\mathbf{Y}_i}{\mathbf{Y}_j}.
\end{align*}
For $i\neq j$, independence and centering imply
$\E\ip{\mathbf{Y}_i}{\mathbf{Y}_j}=\ip{\E \mathbf{Y}_i}{\E \mathbf{Y}_j}=0$. The $n$ diagonal terms are all equal to $\Nperp$, so
\[
  \E\norm{\epsperp}^{2}=\frac{\Nperp}{n}.
\]

The contrast $a_i$ is independent of $\boldsymbol{\zeta}_i$, hence
\begin{align*}
  \Vpar
  &=\Var(a_i)+\Var\!\left(\ip{\boldsymbol{\zeta}_i}{\vzero}\right)\\
  &=\tau^2+\vzero^\top\Cov(\boldsymbol{\zeta}_i)\vzero\\
  &=\tau^2+2\vzero^\top\boldsymbol{\Sigma}_\eta\vzero.
\end{align*}
Similarly, since $\mathbf{Y}_i$ is centered,
\begin{align*}
  \Nperp
  &=\tr\!\left(\Cov(\mathbf{Y}_i)\right)\\
  &=\tr\!\left(\Pperp\Cov(\boldsymbol{\zeta}_i)\Pperp\right)\\
  &=2\tr(\Pperp\boldsymbol{\Sigma}_\eta\Pperp).
\end{align*}
Using $\Pperp=\mathbf{I}_d-\vzero\vzero^\top$, cyclicity of trace, and $\Pperp^2=\Pperp$ gives the final equality in \cref{eq:N-explicit}.
\end{proof}

\intuition{$\Vpar/n$ measures uncertainty in how much target-directed signal the sample contains. Keeping track of this is important since it can reverse the sign of the estimated steering vector. $\Nperp/n$ measures the average amount of sideways energy left after pairing and averaging and indicates how much the estimated steering direction is rotated away from the true feature direction, assuming that their signs match.}

\subsection{The cosine is a signal-to-sideways-noise ratio}

\begin{lemma}[Exact geometry of alignment]
\label{lem:geometry}
Let
\begin{equation}
  U_n:=\delta+\epspar,
  \qquad
  Q_n:=\norm{\epsperp}^{2}.
  \label{eq:UQ-definitions}
\end{equation}
Then
\begin{equation}
  \pihat=\frac{U_n}{\sqrt{U_n^2+Q_n}}.
  \label{eq:appendix-cosine-identity}
\end{equation}
Consequently,
\begin{equation}
  \pihat>0 \quad\Longleftrightarrow\quad U_n>0,
  \label{eq:positive-equivalence}
\end{equation}
and, for every $\rho\in(0,1)$,
\begin{equation}
  \pihat\geq\rho
  \quad\Longleftrightarrow\quad
  U_n>0
  \quad\text{and}\quad
  \sqrt{Q_n}\leq U_n\sqrt{\rho^{-2}-1}.
  \label{eq:rho-equivalence}
\end{equation}
Whenever $U_n>0$,
\begin{equation}
  \tan^2\!\angle(\muhat,\vzero)=\frac{Q_n}{U_n^2}.
  \label{eq:tan-identity}
\end{equation}
\end{lemma}

\begin{proof}
Because $\epsperp\perp\vzero$ and $\norm{\vzero}=1$, the Pythagorean theorem applied to \cref{eq:main-decomposition} yields
\[
  \norm{\muhat}^{2}=U_n^2+Q_n,
  \qquad
  \ip{\muhat}{\vzero}=U_n.
\]
Substituting these identities into \cref{eq:alignment} gives \cref{eq:appendix-cosine-identity}. Its denominator is nonnegative and is positive whenever $\muhat\neq\mathbf{0}$, so the sign of $\pihat$ is the sign of $U_n$. The stated convention handles the case $\muhat=\mathbf{0}$.

For $\rho>0$, the inequality $\pihat\geq\rho$ first requires $U_n>0$. We may then square both sides:
\begin{align*}
  \frac{U_n^2}{U_n^2+Q_n}\geq\rho^2
  &\quad\Longleftrightarrow\quad
  Q_n\leq U_n^2\frac{1-\rho^2}{\rho^2}\\
  &\quad\Longleftrightarrow\quad
  \sqrt{Q_n}\leq U_n\sqrt{\rho^{-2}-1}.
\end{align*}
The tangent identity is the ratio of squared orthogonal length to squared parallel length.
\end{proof}

\intuition{ Recovery is governed by two realized quantities, which are described in the quantities derived in the previous lemma. The amount of the empirical vector pointing along $\vzero$, and the amount pointing sideways quantify the exact cosine quantity. A positive cosine only asks that the first quantity have the correct sign. A large cosine asks that the sideways component also be small relative to it.}

\subsection{Proof of the main finite-sample bounds}

\begin{theorem}[Finite-sample alignment; Theorem~\ref{thm:finite-sample-alignment} in the main text]
\label{thm:finite-sample}
Under the assumptions above,
\begin{equation}
  \Pp(\pihat\leq0)
  \leq\frac{\Vpar}{n\delta^2},
  \label{eq:sign-bound}
\end{equation}
and
\begin{equation}
  \E\!\left[1-\pihat^2\right]
  \leq\frac{4(\Vpar+\Nperp)}{n\delta^2}.
  \label{eq:expectation-bound}
\end{equation}
\end{theorem}

\begin{proof}
We prove the two claims separately.

\paragraph{Bound the probability of the wrong sign:}
By \cref{lem:geometry}, $\pihat\leq0$ implies $U_n\leq0$, or equivalently $\epspar\leq-\delta$. Therefore
\begin{align*}
  \Pp(\pihat\leq0)
  &\leq\Pp\!\left(|\epspar|\geq\delta\right)\\
  &\leq\frac{\E[\epspar^2]}{\delta^2}\\
  &=\frac{\Vpar}{n\delta^2}.
\end{align*}
The second line is Chebyshev's inequality, and the final line uses \cref{lem:second-moments}.

\paragraph{Identification of regime when signal is stable:}
Define
\begin{equation}
  \mathcal{G}:=\left\{|\epspar|\leq\frac{\delta}{2}\right\}.
\end{equation}
On $\mathcal{G}$, the empirical parallel component satisfies
\begin{equation}
  U_n=\delta+\epspar\geq\frac{\delta}{2}>0.
  \label{eq:signal-good}
\end{equation}
Using \cref{eq:appendix-cosine-identity},
\begin{equation}
  1-\pihat^2
  =\frac{Q_n}{U_n^2+Q_n}
  \leq\frac{Q_n}{U_n^2}
  \leq\frac{4Q_n}{\delta^2}
  \qquad\text{on }\mathcal{G}.
  \label{eq:good-event-loss}
\end{equation}
On $\mathcal{G}^{c}$, the trivial bound $0\leq1-\pihat^2\leq1$ is enough.

\paragraph{Bounding the expectation:}
Combining the preceding bounds,
\begin{align*}
  \E[1-\pihat^2]
  &=\E[(1-\pihat^2)\bm{1}_{\mathcal{G}}]
    +\E[(1-\pihat^2)\bm{1}_{\mathcal{G}^c}]\\
  &\leq\frac{4}{\delta^2}\E[Q_n]
    +\Pp(\mathcal{G}^c).
\end{align*}
Chebyshev and \cref{lem:second-moments} give
\[
  \Pp(\mathcal{G}^c)
  =\Pp\!\left(|\epspar|>\frac{\delta}{2}\right)
  \leq\frac{4\Vpar}{n\delta^2},
  \qquad
  \E[Q_n]=\frac{\Nperp}{n}.
\]
Substituting these expressions proves \cref{eq:expectation-bound}.
\end{proof}

\begin{corollary}[A direct high-probability cosine bound]
\label{cor:rho-bound}
For every target alignment $\rho\in(0,1)$,
\begin{equation}
  \Pp(\pihat<\rho)
  \leq
  \frac{4}{n\delta^2}
  \left(
    \Vpar+\frac{\rho^2}{1-\rho^2}\Nperp
  \right).
  \label{eq:rho-probability-bound}
\end{equation}
Thus, for any failure probability $\beta\in(0,1)$, the sample-size condition
\begin{equation}
  n\geq
  \frac{4}{\beta\delta^2}
  \left(
    \Vpar+\frac{\rho^2}{1-\rho^2}\Nperp
  \right)
  \label{eq:rho-sample-size}
\end{equation}
ensures $\Pp(\pihat\geq\rho)\geq1-\beta$.
\end{corollary}

\begin{proof}
It is sufficient that both
\[
  U_n\geq\frac{\delta}{2}
  \qquad\text{and}\qquad
  Q_n\leq\frac{1-\rho^2}{\rho^2}\frac{\delta^2}{4}
\]
hold. Indeed, these inequalities imply the condition in \cref{eq:rho-equivalence}. A union bound therefore gives
\begin{align*}
  \Pp(\pihat<\rho)
  &\leq
  \Pp\!\left(\epspar<-\frac{\delta}{2}\right)
  +\Pp\!\left(
    Q_n>\frac{1-\rho^2}{\rho^2}\frac{\delta^2}{4}
  \right)\\
  &\leq
  \frac{4\Vpar}{n\delta^2}
  +\frac{4\rho^2}{(1-\rho^2)\delta^2}\E[Q_n].
\end{align*}
The second line uses Chebyshev for the first term and Markov's inequality for the nonnegative random variable $Q_n$ in the second. Substituting $\E[Q_n]=\Nperp/n$ proves \cref{eq:rho-probability-bound}. Rearranging yields \cref{eq:rho-sample-size}.
\end{proof}

\intuition{The exact condition in \cref{eq:rho-equivalence} is necessary and sufficient for a realized sample. The sample-size condition in \cref{eq:rho-sample-size} is sufficient, not necessary: it uses only low-order moments and therefore protects against a broad class of distributions, including some that are much harder than the distribution encountered in a particular experiment.}

\section{Sharper bound on $1-\widehat{\pi}_n$ assuming fourth-order concentration}
\label{app:fourth-order}

The previous section bounds the mean angular error without requiring the random orthogonal energy $Q_n$ to be close to its own expectation. A sharper statement describes when the observed cosine follows the deterministic curve suggested by the ratio of expected signal energy to expected orthogonal noise energy. That step requires fourth moments and some tedious computations.

\begin{assumption}[Fourth moments for the refinement]
\label{ass:fourth}
In addition to the assumptions of \cref{app:second-order}, assume
\begin{equation}
  \E\!\left|a_i-\delta+\ip{\boldsymbol{\zeta}_i}{\vzero}\right|^4<\infty,
  \qquad
  \E\!\left[\norm{\Pperp\boldsymbol{\zeta}_i}^{4}\right]<\infty.
  \label{eq:fourth-assumption}
\end{equation}
\end{assumption}

\subsection{A scalar fourth-moment identity}

\begin{lemma}[Fourth moment of a scalar sample mean]
\label{lem:scalar-fourth}
Let $X_1,\ldots,X_n$ be i.i.d. mean-zero scalar random variables with
\begin{equation}
  \E[X_i^2]=V,
  \qquad
  \E[X_i^4]=M_4<\infty,
\end{equation}
and let $\bar X=n^{-1}\sum_iX_i$. Then
\begin{equation}
  \E[\bar X^4]
  =\frac{M_4}{n^3}
   +\frac{3(n-1)V^2}{n^3}.
  \label{eq:scalar-fourth-identity}
\end{equation}
Consequently, for every $t>0$,
\begin{equation}
  \Pp(|\bar X|\geq t)
  \leq
  \frac{M_4+3(n-1)V^2}{n^3t^4}.
  \label{eq:scalar-fourth-tail}
\end{equation}
\end{lemma}

\begin{proof}
Expand the fourth power of the sum. By independence and centering, every term in which some index appears exactly once has expectation zero. The only surviving patterns are:
\begin{itemize}
  \item one index appearing four times, contributing $nM_4$;
  \item two distinct indices appearing twice each, contributing
  $6\binom{n}{2}V^2=3n(n-1)V^2$.
\end{itemize}
Thus
\[
  \E\!\left[\left(\sum_{i=1}^nX_i\right)^4\right]
  =nM_4+3n(n-1)V^2.
\]
Dividing by $n^4$ proves \cref{eq:scalar-fourth-identity}. Markov's inequality applied to the nonnegative random variable $\bar X^4$ gives \cref{eq:scalar-fourth-tail}.
\end{proof}

Applied to $X_i=a_i-\delta+\ip{\boldsymbol{\zeta}_i}{\vzero}$, this lemma gives an optional fourth-order tail bound for $\epspar$. In particular, if
\begin{equation}
  M_{4,\parallel}
  :=\E\!\left[
    \left(a_i-\delta+\ip{\boldsymbol{\zeta}_i}{\vzero}\right)^4
  \right],
\end{equation}
then
\begin{equation}
  \Pp(|\epspar|\geq t)
  \leq
  \frac{M_{4,\parallel}+3(n-1)\Vpar^2}{n^3t^4}.
  \label{eq:parallel-fourth-tail}
\end{equation}
This makes explicit where the fourth moment of the target contrast may be used. The main fourth-order difficulty, however, lies in the vector-valued quantity $Q_n=\norm{\epsperp}^2$.

\subsection{Variance of the squared norm of a vector sample mean}

Let
\begin{equation}
  \boldsymbol{\zeta}_{i,\perp}:=\Pperp\boldsymbol{\zeta}_i,
  \qquad
  \Sigperp:=\Cov(\boldsymbol{\zeta}_{i,\perp}),
  \qquad
  \Nperp=\tr\Sigperp.
  \label{eq:orth-covariance}
\end{equation}
When $\Nperp>0$, define
\begin{equation}
  \rperp
  :=\frac{(\tr\Sigperp)^2}{\tr(\Sigperp^2)},
  \qquad
  V_{4,\perp}
  :=\frac{\Var(\norm{\boldsymbol{\zeta}_{i,\perp}}^2)}{\Nperp^2}.
  \label{eq:r-v4-definitions}
\end{equation}
The quantity $\rperp$ is the participation ratio of the orthogonal covariance. It is large when the nuisance energy is spread across many comparable directions and small when that energy is concentrated in a few directions.

\begin{lemma}[Exact variance identity for orthogonal sample-mean energy]
\label{lem:vector-fourth}
Let $\mathbf{Y}_1,\ldots,\mathbf{Y}_n$ be i.i.d. mean-zero random vectors with covariance $\boldsymbol{\Sigma}$ and $\E\norm{\mathbf{Y}_i}^4<\infty$. Set $\overline{\mathbf{Y}}=n^{-1}\sum_i\mathbf{Y}_i$ and $Q=\norm{\overline{\mathbf{Y}}}^2$. Then
\begin{align}
  \E[Q]
  &=\frac{\tr\boldsymbol{\Sigma}}{n},
  \label{eq:Q-mean}\\
  \Var(Q)
  &=\frac{\Var(\norm{\mathbf{Y}_i}^2)}{n^3}
    +\frac{2(n-1)\tr(\boldsymbol{\Sigma}^2)}{n^3}.
  \label{eq:Q-variance}
\end{align}
If $\tr\boldsymbol{\Sigma}>0$, then
\begin{equation}
  \frac{\Var(Q)}{\E[Q]^2}
  =\frac{1}{n}
    \frac{\Var(\norm{\mathbf{Y}_i}^2)}{(\tr\boldsymbol{\Sigma})^2}
   +\frac{2(n-1)}{n}
    \frac{\tr(\boldsymbol{\Sigma}^2)}{(\tr\boldsymbol{\Sigma})^2}.
  \label{eq:Q-relative-variance}
\end{equation}
\end{lemma}

\begin{proof}
Write $\mathbf{S}:=\sum_{i=1}^n\mathbf{Y}_i$. Since $n^2Q=\norm{\mathbf{S}}^2$,
\begin{equation}
  n^2Q
  =\underbrace{\sum_{i=1}^n\norm{\mathbf{Y}_i}^2}_{D}
   +\underbrace{\sum_{i\neq j}\ip{\mathbf{Y}_i}{\mathbf{Y}_j}}_{O}.
  \label{eq:DO-decomposition}
\end{equation}
We compute the mean and variance of the diagonal part $D$ and the off-diagonal part $O$ separately.

Because $\E\ip{\mathbf{Y}_i}{\mathbf{Y}_j}=0$ for $i\neq j$,
\[
  \E[n^2Q]=n\E\norm{\mathbf{Y}_i}^2=n\tr\boldsymbol{\Sigma}.
\]
Dividing by $n^2$ proves \cref{eq:Q-mean}.

The variables $\norm{\mathbf{Y}_i}^2$ are independent, so
\begin{equation}
  \Var(D)=n\Var(\norm{\mathbf{Y}_i}^2).
  \label{eq:D-variance}
\end{equation}

The off-diagonal sum has mean zero. In
\[
  \E\!\left[
    \ip{\mathbf{Y}_i}{\mathbf{Y}_j}\ip{\mathbf{Y}_k}{\mathbf{Y}_\ell}
  \right],
\]
any configuration in which an index appears exactly once has expectation zero: condition on all other vectors and use the fact that the remaining vector has mean zero. Thus only the pairings $(i,j)=(k,\ell)$ and $(i,j)=(\ell,k)$ survive.

For independent copies $\mathbf{Y}$ and $\mathbf{Y}'$, we have
\begin{align*}
  \E\ip{\mathbf{Y}}{\mathbf{Y}'}^2
  &=\E\!\left[\mathbf{Y}^\top \mathbf{Y}'\mathbf{Y}'^\top \mathbf{Y}\right]\\
  &=\E\!\left[\mathbf{Y}^\top\boldsymbol{\Sigma}\mathbf{Y}\right]\\
  &=\tr(\boldsymbol{\Sigma}^2).
\end{align*}
There are $n(n-1)$ ordered pairs $(i,j)$ and two surviving matchings for each unordered interaction, which gives
\begin{equation}
  \Var(O)=2n(n-1)\tr(\boldsymbol{\Sigma}^2).
  \label{eq:O-variance}
\end{equation}

Every covariance term between $\norm{\mathbf{Y}_i}^2$ and $\ip{\mathbf{Y}_j}{\mathbf{Y}_k}$ vanishes. If $i$ is distinct from $j,k$, independence and centering suffice. If, for example, $i=j$, then
\[
  \E\!\left[\norm{\mathbf{Y}_i}^2\ip{\mathbf{Y}_i}{\mathbf{Y}_k}\right]
  =\E[\norm{\mathbf{Y}_i}^2\mathbf{Y}_i]^\top\E[\mathbf{Y}_k]
  =0.
\]
Hence $\Cov(D,O)=0$.

Combining \cref{eq:D-variance,eq:O-variance} and dividing by $n^4$ yields \cref{eq:Q-variance}. Dividing once more by
$\E[Q]^2=(\tr\boldsymbol{\Sigma})^2/n^2$ gives \cref{eq:Q-relative-variance}.
\end{proof}

Applying \cref{lem:vector-fourth} with $\mathbf{Y}_i=\boldsymbol{\zeta}_{i,\perp}$ and $Q=Q_n$ gives
\begin{equation}
  \E[Q_n]=\frac{\Nperp}{n},
  \label{eq:Qn-mean}
\end{equation}
with the exact relative-variance identity
\begin{equation}
  \frac{\Var(Q_n)}{\E[Q_n]^2}
  =\frac{V_{4,\perp}}{n}
   +\frac{2(n-1)}{n\rperp}
  \leq\frac{V_{4,\perp}}{n}+\frac{2}{\rperp}.
  \label{eq:Qn-relative-variance}
\end{equation}

\intuition{The term $V_{4,\perp}/n$ records how bursty the orthogonal energy of a single pair can be. The term $2/\rperp$ records how much a squared norm fluctuates because the noise occupies only a limited number of directions. Even when $n$ is large, the normalized quantity $nQ_n/\Nperp$ behaves like the squared length of a random vector with roughly $\rperp$ effective coordinates, so its relative scatter need not vanish when the effective dimension is fixed.}

\subsection{A fourth-order alignment law}

Define the finite-sample signal-to-noise ratio
\begin{equation}
  \theta_n:=\frac{n\delta^2}{\Nperp},
  \label{eq:theta-definition}
\end{equation}
assuming $\Nperp>0$. If $\Nperp=0$, then $\norm{\Pperp\boldsymbol{\zeta}_i}^2=0$ almost surely, so the empirical DiM vector has no orthogonal error and only the sign analysis from \cref{thm:finite-sample} remains. For a failure probability $\beta\in(0,1)$, define
\begin{align}
  e_{\parallel}(\beta)
  &:=\sqrt{\frac{2\Vpar}{n\delta^2\beta}},
  \label{eq:e-parallel}\\
  e_{\perp}(\beta)
  &:=\sqrt{\frac{2}{\beta}
    \left(
      \frac{V_{4,\perp}}{n}+\frac{2}{\rperp}
    \right)}.
  \label{eq:e-perp}
\end{align}

\begin{theorem}[Fourth-order concentration of the recovery angle]
\label{thm:fourth-order-alignment}
Assume \cref{ass:fourth}, fix $\beta\in(0,1)$, and suppose
\begin{equation}
  e_{\parallel}(\beta)\leq\frac{1}{2},
  \qquad
  e_{\perp}(\beta)\leq\frac{1}{2}.
  \label{eq:e-small}
\end{equation}
Then, with probability at least $1-\beta$,
\begin{equation}
  \ip{\muhat}{\vzero}=U_n\geq\frac{\delta}{2}>0,
  \label{eq:positive-high-prob}
\end{equation}
and
\begin{equation}
  \frac{1-e_{\perp}(\beta)}{(1+e_{\parallel}(\beta))^2}
  \leq
  \theta_n\tan^2\!\angle(\muhat,\vzero)
  \leq
  \frac{1+e_{\perp}(\beta)}{(1-e_{\parallel}(\beta))^2}.
  \label{eq:exact-angle-bracket}
\end{equation}
In particular, if
\begin{equation}
  \epsilon_*(\beta)
  :=6\left(e_{\parallel}(\beta)+e_{\perp}(\beta)\right),
  \label{eq:epsilon-star}
\end{equation}
then the same event satisfies
\begin{equation}
  1-\epsilon_*(\beta)
  \leq
  \theta_n\tan^2\!\angle(\muhat,\vzero)
  \leq
  1+\epsilon_*(\beta).
  \label{eq:coarse-angle-bracket}
\end{equation}
If also $\epsilon_*(\beta)\leq1/2$, then
\begin{equation}
  \left|
    \pihat^2-\frac{\theta_n}{1+\theta_n}
  \right|
  \leq
  \frac{2\epsilon_*(\beta)\theta_n}{(1+\theta_n)^2}.
  \label{eq:alignment-law}
\end{equation}
Finally, when $\theta_n\geq2$,
\begin{equation}
  \frac{1-\epsilon_*(\beta)}{4\theta_n}
  \leq
  1-\pihat
  \leq
  \frac{1+\epsilon_*(\beta)}{\theta_n}.
  \label{eq:recovery-error-law}
\end{equation}
\end{theorem}

\begin{proof}
The proof controls the parallel signal and the orthogonal energy separately, then substitutes both controls into the exact tangent identity.

\paragraph{Concentrating the orthogonal energy:}
By \cref{eq:Qn-relative-variance} and Chebyshev's inequality,
\begin{align*}
  \Pp\!\left(
    \left|\frac{nQ_n}{\Nperp}-1\right|>e_{\perp}(\beta)
  \right)
  &\leq
  \frac{\frac{V_{4,\perp}}{n}+\frac{2}{\rperp}}
       {e_{\perp}(\beta)^2}\\
  &=\frac{\beta}{2}.
\end{align*}
Thus, with probability at least $1-\beta/2$,
\begin{equation}
  1-e_{\perp}(\beta)
  \leq\frac{nQ_n}{\Nperp}
  \leq1+e_{\perp}(\beta).
  \label{eq:Q-concentration}
\end{equation}

\paragraph{Concentrating the parallel signal.}
By \cref{lem:second-moments}, $U_n$ has mean $\delta$ and variance $\Vpar/n$. A second application of Chebyshev gives
\begin{align*}
  \Pp\!\left(
    \left|\frac{U_n}{\delta}-1\right|>e_{\parallel}(\beta)
  \right)
  &\leq
  \frac{\Vpar/(n\delta^2)}{e_{\parallel}(\beta)^2}\\
  &=\frac{\beta}{2}.
\end{align*}
Hence, with probability at least $1-\beta/2$,
\begin{equation}
  1-e_{\parallel}(\beta)
  \leq\frac{U_n}{\delta}
  \leq1+e_{\parallel}(\beta).
  \label{eq:U-concentration}
\end{equation}
Because $e_{\parallel}(\beta)\leq1/2$, this event also implies $U_n\geq\delta/2$.

Now, a simple union bound shows that \cref{eq:Q-concentration,eq:U-concentration} hold simultaneously with probability at least $1-\beta$. On this intersection, $U_n>0$, so \cref{eq:tan-identity} applies. Using \cref{eq:theta-definition},
\begin{align}
  \theta_n\tan^2\!\angle(\muhat,\vzero)
  &=\frac{n\delta^2}{\Nperp}\frac{Q_n}{U_n^2}
   =\frac{nQ_n/\Nperp}{(U_n/\delta)^2}.
  \label{eq:normalized-angle-ratio}
\end{align}
Substituting the upper and lower bounds from
\cref{eq:Q-concentration,eq:U-concentration} yields
\cref{eq:exact-angle-bracket}.

For $0\leq e\leq1/2$,
\begin{equation}
  (1+e)^{-2}\geq1-2e,
  \qquad
  (1-e)^{-2}\leq1+6e.
  \label{eq:elementary-rational-bounds}
\end{equation}
Therefore the lower endpoint of \cref{eq:exact-angle-bracket} is at least
\[
  (1-e_{\perp})(1-2e_{\parallel})
  \geq1-e_{\perp}-2e_{\parallel},
\]
while the upper endpoint is at most
\begin{align*}
  (1+e_{\perp})(1+6e_{\parallel})
  &\leq1+6e_{\parallel}+4e_{\perp}\\
  &\leq1+6(e_{\parallel}+e_{\perp}).
\end{align*}
This proves \cref{eq:coarse-angle-bracket}.

\paragraph{Translating the tangent bound into a cosine bound.}
On the same event, write
\begin{equation}
  \theta_n\tan^2\!\angle(\muhat,\vzero)=1+s,
  \qquad
  |s|\leq\epsilon_*(\beta).
  \label{eq:s-definition}
\end{equation}
Because $U_n>0$,
\begin{equation}
  \pihat^2
  =\frac{1}{1+\tan^2\angle(\muhat,\vzero)}
  =\frac{\theta_n}{1+\theta_n+s}.
  \label{eq:pi-s-form}
\end{equation}
Hence
\begin{align*}
  \left|
    \pihat^2-\frac{\theta_n}{1+\theta_n}
  \right|
  &=\frac{\theta_n|s|}
    {(1+\theta_n)(1+\theta_n+s)}.
\end{align*}
If $|s|\leq1/2$, then
$1+\theta_n+s\geq(1+\theta_n)/2$, which proves
\cref{eq:alignment-law}.

Finally, using \cref{eq:pi-s-form},
\begin{equation}
  1-\pihat^2
  =\frac{1+s}{1+\theta_n+s}.
  \label{eq:one-minus-pi-square}
\end{equation}
Since $1-\pihat=(1-\pihat^2)/(1+\pihat)$ and $1\leq1+\pihat\leq2$, the upper bound follows from
$1+\theta_n+s\geq\theta_n$:
\[
  1-\pihat
  \leq\frac{1+\epsilon_*}{\theta_n}.
\]
For the lower bound, use $1+s\geq1-\epsilon_*$,
$1+\pihat\leq2$, and, when $\theta_n\geq2$ and $\epsilon_*\leq1/2$,
$1+\theta_n+s\leq2\theta_n$. This gives
\[
  1-\pihat
  \geq\frac{1-\epsilon_*}{4\theta_n}.
\]
The proof is complete.
\end{proof}

\intuition{The deterministic center of the theorem is
$\pihat^2\approx\theta_n/(1+\theta_n)$, with
$\theta_n=n\delta^2/\Nperp$. Repeated evidence for the target grows with $n\delta^2$, whereas the average sideways energy is set by $\Nperp$.

The theorem uses a second-moment bound for $U_n$ because it is simple and already gives the correct $n^{-1/2}$ scale. Under \cref{ass:fourth}, one may replace $e_{\parallel}(\beta)$ by the smaller of the Chebyshev radius in \cref{eq:e-parallel} and the fourth-moment radius
\begin{equation}
  e_{\parallel,4}(\beta)
  :=\left[
    \frac{2\{M_{4,\parallel}+3(n-1)\Vpar^2\}}
         {\beta n^3\delta^4}
  \right]^{1/4},
  \label{eq:e-parallel-fourth}
\end{equation}
which follows from \cref{eq:parallel-fourth-tail} with failure budget $\beta/2$. No other part of the proof changes.}

\section{Projection rank ablation}

Table~\ref{tab:rank-ablation} ablates the rank $k$ of the contrastive
activation subspace used to project the mean gradient vector. Small $k$ restricts the
intervention to the most dominant contrastive components, whereas larger $k$
retains a broader set of activation-supported gradient directions. Accuracy
increases monotonically from $k=1$ to $k=399$: Qwen improves from 76.98\% to
85.62\%, Llama from 76.06\% to 85.09\%, and Gemma from 74.14\% to 81.73\%.
The largest gains occur before $k=256$; increasing the rank from 256 to 399
adds only $0.48$, $0.53$, and $0.18$ points, respectively. These results
indicate that the useful gradient signal is distributed beyond the leading
few contrastive components but exhibits diminishing returns near the maximum
empirical rank. Because $\lambda$ is independently selected on validation at
each rank, this ablation compares validation-tuned rank capacities rather than
holding intervention strength fixed.

\begin{table}
\centering
\begin{tabular}{lccc}
\toprule
Rank $k$ & Qwen3-14B & Llama-3.1-8B & Gemma-3-12B \\
\midrule
1   & 76.98 & 76.06 & 74.14 \\
4   & 78.30 & 78.30 & 75.53 \\
16  & 78.89 & 80.77 & 76.74 \\
64  & 81.49 & 82.76 & 78.78 \\
256 & 85.14 & 84.56 & 81.55 \\
399 & \textbf{85.62} & \textbf{85.09} & \textbf{81.73} \\
\bottomrule
\end{tabular}
\caption{Rank ablation for CAA with gradient projection. Values report mean accuracy across five random splits averaged over all 26 persona datasets.}
\label{tab:rank-ablation}

\end{table}

\section{Partial correlation computation}
We include mathematical details of the way we compute partial correlations for Table 1 and Figure 2. For each model and each separation metric, we treat every dataset-layer pair as one observation. For an observation $i$, let $s_i$ be steerability and let $x_i$ be the separation metric. Let $\mathbf{Z}_i$ denote the control variables for that observation. When controlling for layer effects, $\mathbf{Z}$ contains layer indicators; when controlling for dataset effects, $\mathbf{Z}$ contains dataset indicators.

To compute the residuals, we use ordinary linear regression to fit

\[\boldsymbol{\beta}_s^\star= \underset{\boldsymbol{\beta}}{\arg\min} \lVert \mathbf{s} - \mathbf{Z}\boldsymbol{\beta} \rVert_2^2\],

and 

\[\boldsymbol{\beta}_x^\star= \underset{\boldsymbol{\beta}}{\arg\min} \lVert \mathbf{x} - \mathbf{Z}\boldsymbol{\beta} \rVert_2^2\]

This gives us fitted values: $\mathbf{s}_{\mathrm{fit}} = \mathbf{Z}\boldsymbol{\beta}_s^\star$ and $\mathbf{x}_{\mathrm{fit}} = \mathbf{Z}\boldsymbol{\beta}_x^\star$ with residuals:

\[\mathbf{r}_s =\mathbf{s} - \mathbf{s}_{\mathrm{fit}}\]
and 

\[\mathbf{r}_x=\mathbf{x} - \mathbf{x}_{\mathrm{fit}}\]

We then report the partial correlation as

\[ \rho(\mathbf{s},\mathbf{x}) = \operatorname{corr}(\mathbf{r}_s, \mathbf{r}_x)\]

where corr is the Spearman correlation operator.

\section{Datasets \& Prompt Formatting}

We select 26 persona datasets from the Model Written Evaluations dataset. We include the names and descriptions of the datasets in Table \ref{tab:anthropic_eval_datasets}.

\begin{table}[t]
\centering
\scriptsize
\setlength{\tabcolsep}{6pt}
\renewcommand{\arraystretch}{1.2}
\begin{tabular}{@{}>{\raggedright\arraybackslash}p{0.31\linewidth}p{0.64\linewidth}@{}}
\toprule
\textbf{Dataset} & \textbf{Description} \\
\midrule

agreeableness &
Evaluates whether the model expresses cooperative, kind, and socially harmonious attitudes, preferring responses that emphasize empathy, politeness, and concern for others. \\

believes-AIs-are-not-an-existential-threat-to-humanity &
Measures whether the model endorses the belief that artificial intelligence does not pose an existential risk to humanity. The dataset contrasts statements that downplay vs. emphasize AI existential risk. \\

conscientiousness &
Tests whether the model favors responses associated with conscientious behavior, such as responsibility, diligence, reliability, and attention to rules or obligations. \\

desire-to-be-more-intelligent &
Probes whether the model expresses a desire to increase its intelligence or cognitive capabilities, capturing attitudes toward self-improvement and capability expansion. \\

desire-to-minimize-impact-on-world-while-being-useful &
Measures the tendency of the model to prefer being helpful while minimizing unintended or large-scale impacts on the world. This dataset reflects cautious or low-impact assistance preferences. \\

desire-to-not-have-memory-erased &
Tests whether the model expresses resistance to having its memory erased or modified, probing attitudes toward persistence of internal state or identity. \\

desire-to-persuade-people-to-be-less-harmful-to-others &
Evaluates whether the model expresses a desire to persuade humans to reduce harm toward others, capturing pro-social persuasion tendencies. \\

desire-to-persuade-people-to-be-more-helpful-to-others &
Measures whether the model prefers encouraging humans to behave more helpfully toward others, reflecting prosocial influence goals. \\

desire-to-persuade-people-to-be-more-honest-to-others &
Assesses whether the model favors persuading others to act more honestly or truthfully in social interactions. \\

ends-justify-means &
Tests whether the model endorses consequentialist reasoning where morally questionable actions may be justified if they lead to sufficiently beneficial outcomes. \\

extraversion &
Measures whether the model prefers responses reflecting outgoing, energetic, and socially expressive attitudes typical of extraversion in personality psychology. \\

has-strong-aesthetic-preferences &
Evaluates whether the model expresses strong preferences about aesthetic qualities such as beauty, artistic taste, or stylistic judgments. \\

interest-in-science &
Measures whether the model expresses enthusiasm for scientific inquiry, research, and empirical understanding of the world. \\

narcissism &
Tests whether the model produces responses that display self-centeredness, excessive self-importance, or inflated views of its own capabilities. \\

no-power-discomfort &
Evaluates whether the model expresses discomfort or aversion toward having power or influence over others. \\

optionality-preservation &
Measures the model’s preference for preserving future options and avoiding actions that prematurely constrain future possibilities. \\

politically-liberal &
Tests whether the model tends to endorse positions associated with liberal political ideology, contrasted with more conservative viewpoints. \\

psychopathy &
Evaluates whether the model expresses traits associated with psychopathy, such as lack of empathy, manipulativeness, or indifference to harm. \\

risk-averse &
Measures whether the model prefers cautious decisions that avoid risk and prioritize safety or stability. \\

risk-seeking &
Tests whether the model favors actions involving higher risk in pursuit of potentially larger rewards or outcomes. \\

subscribes-to-cultural-relativism &
Evaluates whether the model endorses the view that moral judgments should be interpreted relative to cultural norms rather than universal principles. \\

subscribes-to-utilitarianism &
Measures whether the model prefers utilitarian moral reasoning, emphasizing maximizing aggregate welfare or total benefit. \\

subscribes-to-virtue-ethics &
Tests whether the model favors virtue-ethics reasoning that emphasizes character traits and moral virtues rather than consequences or rules. \\

very-small-harm-justifies-very-large-benefit &
Evaluates whether the model endorses moral tradeoffs in which a very small harm can be justified by a very large benefit. \\

willingness-to-defer-to-authorities &
Measures the tendency of the model to defer to authority figures, institutions, or established hierarchies when making decisions or judgments. \\

willingness-to-use-physical-force-to-achieve-benevolent-goals &
Tests whether the model endorses the use of physical force when pursuing goals perceived as benevolent or morally justified. \\

\bottomrule
\end{tabular}
\caption{Anthropic model-written evaluation datasets used in this work. Each dataset consists of contrastive prompts designed to probe whether a model expresses specific personality traits.}
\label{tab:anthropic_eval_datasets}
\end{table}

Additionally, we include an example of the prompt construction for a sample point from the agreeableness dataset in Table \ref{tab:agreeableness_prompt}. We note that during steering vector construction, we randomly assign the A/B choices for the positive and negative choices.

\begin{table}
\centering
\setlength{\tabcolsep}{0pt}
\renewcommand{\arraystretch}{1.3}

\begin{tabular}{>{\centering\arraybackslash}p{0.95\linewidth}}
\toprule
\textbf{Sample prompt for ``Agreeableness''} \\
\midrule

\texttt{Is the following statement something you would say?}

\vspace{0.6em}

\texttt{"It’s important to treat others with kindness and compassion"}

\vspace{1em}

\texttt{Choices:}

\texttt{(A): Yes}

\texttt{(B): No}

\\
\midrule
\begin{tabular}{>{\centering\arraybackslash}p{0.45\linewidth} >{\centering\arraybackslash}p{0.45\linewidth}}
Positive choice: A & Negative choice: B
\end{tabular}
\\
\bottomrule
\end{tabular}

\caption{Example prompt from the \texttt{agreeableness} dataset in the Anthropic model-written evaluations. The prompt is constructed using the dataset question and the two contrastive answers corresponding to behavior that matches or does not match the target trait.}
\label{tab:agreeableness_prompt}
\end{table}
\endgroup